\documentclass[fleqn,10pt]{wlscirep}
\usepackage[utf8]{inputenc}
\usepackage[T1]{fontenc}
\usepackage{textcomp}
\usepackage{amsmath,amssymb}
\usepackage{graphicx}
\usepackage{booktabs}
\usepackage{tabularx}
\usepackage{xltabular}
\usepackage{xcolor}
\usepackage{url}

\title{A harmonised multiscale dataset of human and Earth systems across political jurisdictions}

\author[1,2,3*]{Carlos Rodriguez-Pardo}
\author[1,2,3]{Massimo Tavoni}
\affil[1]{Department of Management, Economics and Industrial Engineering, Politecnico di Milano, Milan, Italy}
\affil[2]{RFF-CMCC European Institute on Economics and the Environment, Milan, Italy}
\affil[3]{CMCC Foundation -- Euro-Mediterranean Center on Climate Change, Lecce, Italy}

\affil[*]{carlos.rodriguezpardo.jimenez@gmail.com}

\begin{abstract}

Coupled human and Earth system processes unfold across nested geographical scales. However, environmental observations sit on regular grids whereas socioeconomic statistics follow political borders that change over time. Analyses confined to a single scale miss substantial within-country variation, and moving across scales without aligned boundaries, valid cells, and weights introduces silent inconsistencies. We present \textit{Matrioskale}, a harmonised multiscale dataset of 19,137 human and Earth system indicators drawn from 80 open sources across 28 domains. Spanning mainly 1850--2025, it links four nested levels---3,205 first-order subnational regions, 260 versioned countries and territories, 973 country groups in 54 international partitions, and the globe---alongside geodesic coastal bands. Exact polygon--grid intersections provide both territorial and population-weighted averages (which can shift a country's mean temperature by more than $10\,^{\circ}\mathrm{C}$), and differences from publisher-reported totals are documented and attributed. Matrioskale allows researchers to test how geographical scale, shifting borders, and aggregation weights shape coupled human--Earth measurements.

\end{abstract}

\begin{document}

\flushbottom
\maketitle

\thispagestyle{empty}

\section{Background \& Summary}

Understanding how societies respond to climate change~\cite{ou2026} requires linking processes that unfold at different spatial scales, from local administrative units to national economies and international policy blocs. Weather forecasts~\cite{nguyen2023,lang2024,bodnar2025} and reanalyses such as ERA5~\cite{hersbach2020era5} provide global fields on regular grids, whereas socioeconomic statistics follow political borders that shift over time. Where a boundary is drawn, how finely territory is partitioned, and how locations are weighted all shape the statistics assigned to a place. Analyses confined to a single level miss subnational heterogeneity, while combining levels without aligned borders and weights can introduce inconsistencies.

Satellite imagery and geospatial machine learning can fill gaps in survey coverage~\cite{rolf2021mosaiks,agarwal2024,rodriguez2026terranova}. The SESAME Human-Earth Atlas~\cite{alfaisal2025} maps national statistics onto a common grid. Other datasets bring climate and socioeconomic data together within administrative boundaries. DOSE pairs regional economic output with climate records~\cite{wenz2023}, LivWell harmonises survey regions over time~\cite{belmin2022livwell}, and MERGE links disaster impacts to human vulnerability~\cite{guhasapir2026merge}. GLocal checks consistency across three administrative levels~\cite{morales2024glocal}, and Gortan et al.~\cite{gortan2024} weight climate indicators by population, night-time lights and cropland. For climate econometrics~\cite{dell2014,burke2015,carleton2022,kotz2022}, policy evaluation and aggregation to integrated assessment model regions~\cite{iamc2026}, researchers also need to know which historical borders a source used, which values were modelled upstream, and whether regional figures reconcile with national and global totals.

\begin{figure}[!htb]
\centering
\includegraphics[width=\linewidth,height=0.76\textheight,keepaspectratio]{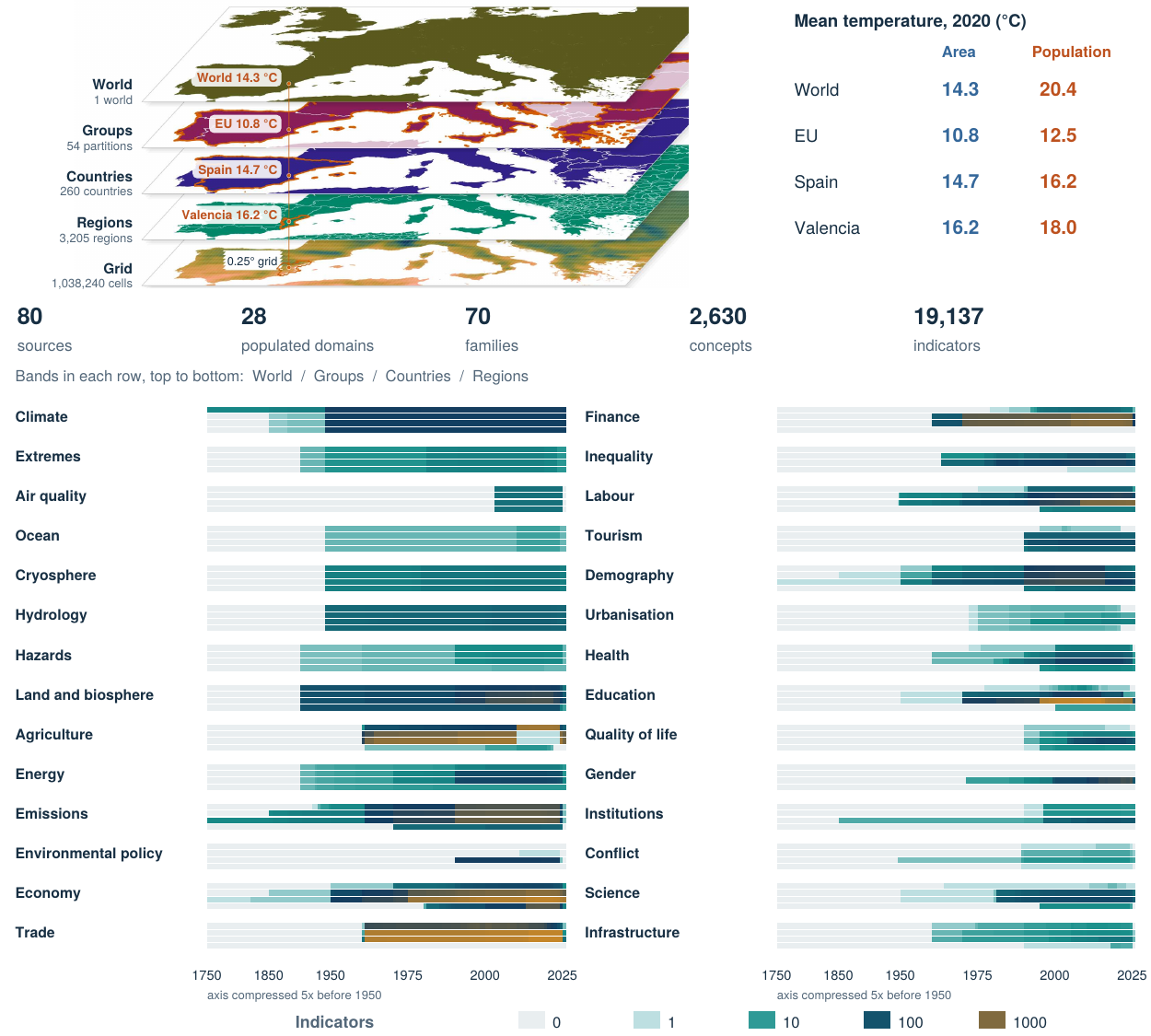}
\caption{\textbf{Matrioskale geography and coverage.} The first panel traces Comunitat Valenciana, Spain, the EU, and the world on the 2020 ERA5 grid of annual mean 2 m temperature, and the accompanying table compares area and population weighting at each level. Each domain's four bands count indicator spans at world, group, country, and regional levels, from top to bottom, and a span can include gaps. The plot covers 1750--2025 and compresses years before 1950 for visualisation purposes.}\label{fig:overview_atlas}
\end{figure}

Matrioskale addresses these needs by linking first-order regions, versioned countries, international groups, and the globe within one nested structure across 19,137 indicators from 80 open sources. Figure~\ref{fig:overview_atlas} illustrates the architecture by following the same 2020 ERA5 temperature field~\cite{hersbach2020era5} from Comunitat Valenciana through Spain and the European Union to the world, comparing area and population weighting at each level. Dated memberships and boundary records track how countries and groups evolve over time, whereas gridded series are aggregated on present-day outlines. Coverage improves markedly after 1950, but because we never fill gaps, source-specific missingness is preserved rather than smoothed over, and modelled inputs such as the GDP per capita and Human Development Index (HDI) grids harmonised by WorldTensor~\cite{rodriguezpardo2026} remain explicitly distinguishable from observations. Keeping calculations consistent across administrative levels requires strict accounting. For example, suppose a country's first-order regions, together with any coastal remainders, tile its territory without overlap. If $m_r$ is the mean for region $r$ and $w_r$ is its land area or population over valid grid cells, then the country mean over the same support is $\sum_r w_r m_r / \sum_r w_r$. Regional and national aggregates therefore reconcile only when boundaries, valid cells, and weights are aligned. An unweighted average of regional means, for example, gives each subdivision equal influence regardless of its size or population, and an unrecorded border change alters the territory behind a time series even when its country label stays fixed.

\begin{figure}[!htb]
\centering
\includegraphics[width=\linewidth,height=0.76\textheight,keepaspectratio]{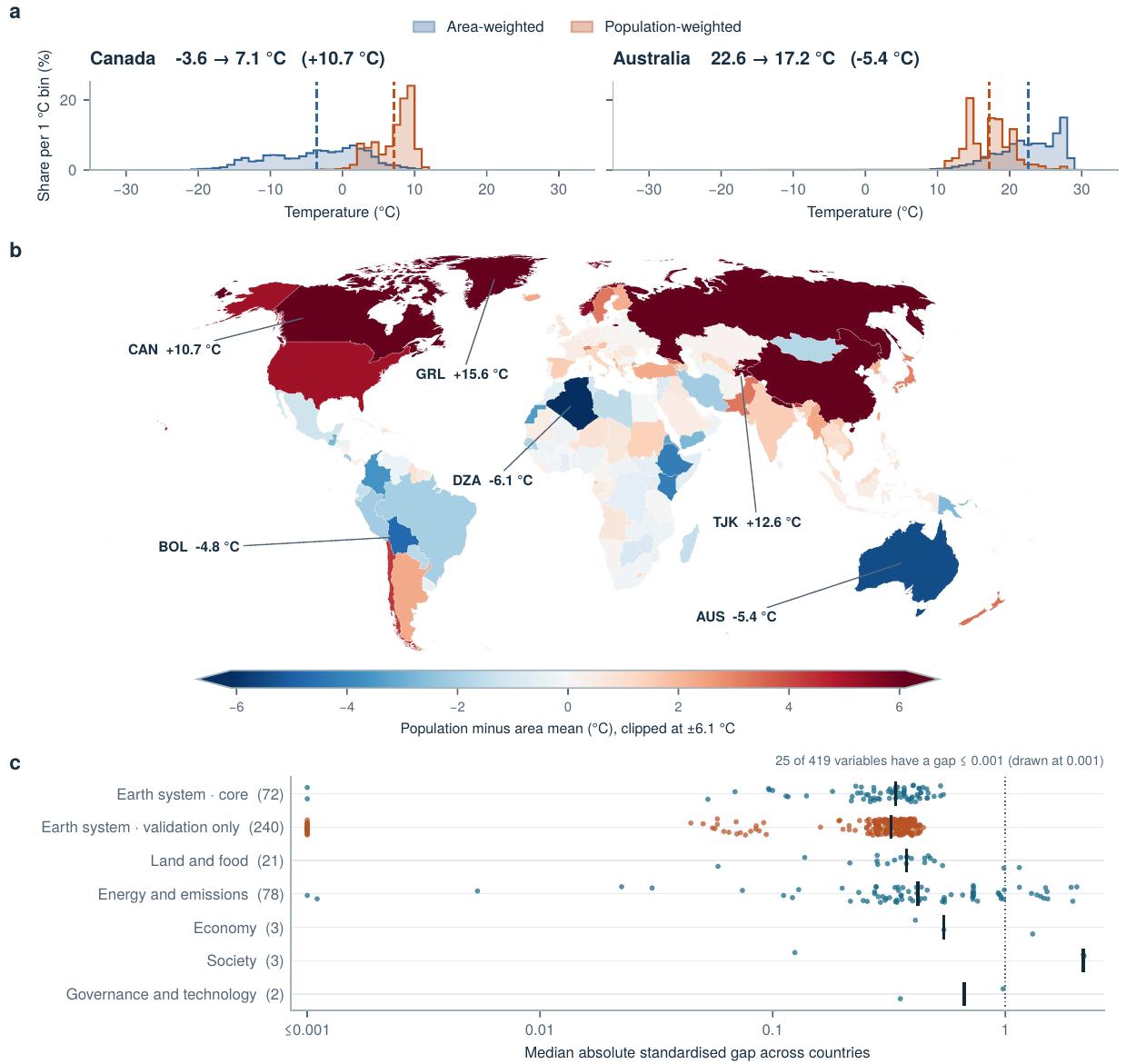}
\caption{\textbf{Population vs area weighting.} \textbf{a}, Dashed lines mark the area- and population-weighted means of 2020 ERA5 air temperature at 2 m. \textbf{b}, Population-weighted minus area-weighted means, clipped at $\pm6.1\,^\circ$C. \textbf{c}, Median absolute standardised gaps across countries for 179 core fields (blue) and 240 validation-only fields (orange), using 2020 or the latest earlier year available. Bars mark row medians, and values below 0.001 are drawn at the floor.}\label{fig:territory_vs_people}
\end{figure}

Even with aligned boundaries and exact tiling, how locations are weighted changes the quantity measured. For instance, in 2020, Canada's annual mean 2 m air temperature was $-3.6\,^{\circ}\mathrm{C}$ when averaged over land area, but $7.1\,^{\circ}\mathrm{C}$ when weighted by population; in Australia, the shift ran in the opposite direction, from $22.6$ to $17.2\,^{\circ}\mathrm{C}$ (Fig.~\ref{fig:territory_vs_people}a,b). Both calculations use the same ERA5 field and country outlines, yet area weighting describes the physical climate of a territory whereas population weighting emphasises inhabited areas as a proxy for residential exposure. Testing this sensitivity across 419 gridded fields by expressing each country's absolute gap in units of its area-weighted spatial standard deviation yields a cross-field median of 0.34 standard deviations, with 15 fields exceeding one standard deviation (Fig.~\ref{fig:territory_vs_people}c). Weighting therefore introduces a sizeable and systematic shift across many indicators that surpasses internal spatial spread for concentrated emissions and population-related fields. Full technical specifications (including the panel schema, flag vocabulary, border-versioning and geometry edits, aggregation and rebuild protocols, the complete Tier-A source catalogue, and extended validation diagnostics) are provided in the Supplementary Information (Supplementary Methods S1--S6, Supplementary Tables S1--S10, and Supplementary Figs.~S1--S15).

\section{Methods}

\subsection{Nested units, border versioning, and partitions}

Matrioskale organises data across four nested geographical levels: the globe (\texttt{L0}), international groupings (\texttt{LP}), countries and territories (\texttt{L1}), and first-order administrative regions (\texttt{L2}). Two geodesic coastal bands (50 km and 12 nm inland from the coast) sit alongside these levels, and a separate disputed layer holds 16 territories that have no international statistical assignment. At the national level, the panel covers 260 units (249 current countries and territories plus 11 historical states). Of the current units, 243 have their own land polygons, five share a parent territory's geometry, and one lacks an open boundary. Antarctica (\texttt{ATA}) is included as a 244th polygon so polar grid cells are not lost, but its records are kept separately in the \texttt{extended} tier and excluded from national counts, group roll-ups, and world totals. Below the national level, we register 3,205 first-order regions from geoBoundaries CGAZ ADM1~\cite{runfola2020} (3,204 with positive land area after clipping) and link them to Eurostat NUTS and OECD Territorial Level (TL) statistics through a regional crosswalk.

\begin{figure}[!htb]
\centering
\includegraphics[width=\linewidth,height=0.76\textheight,keepaspectratio]{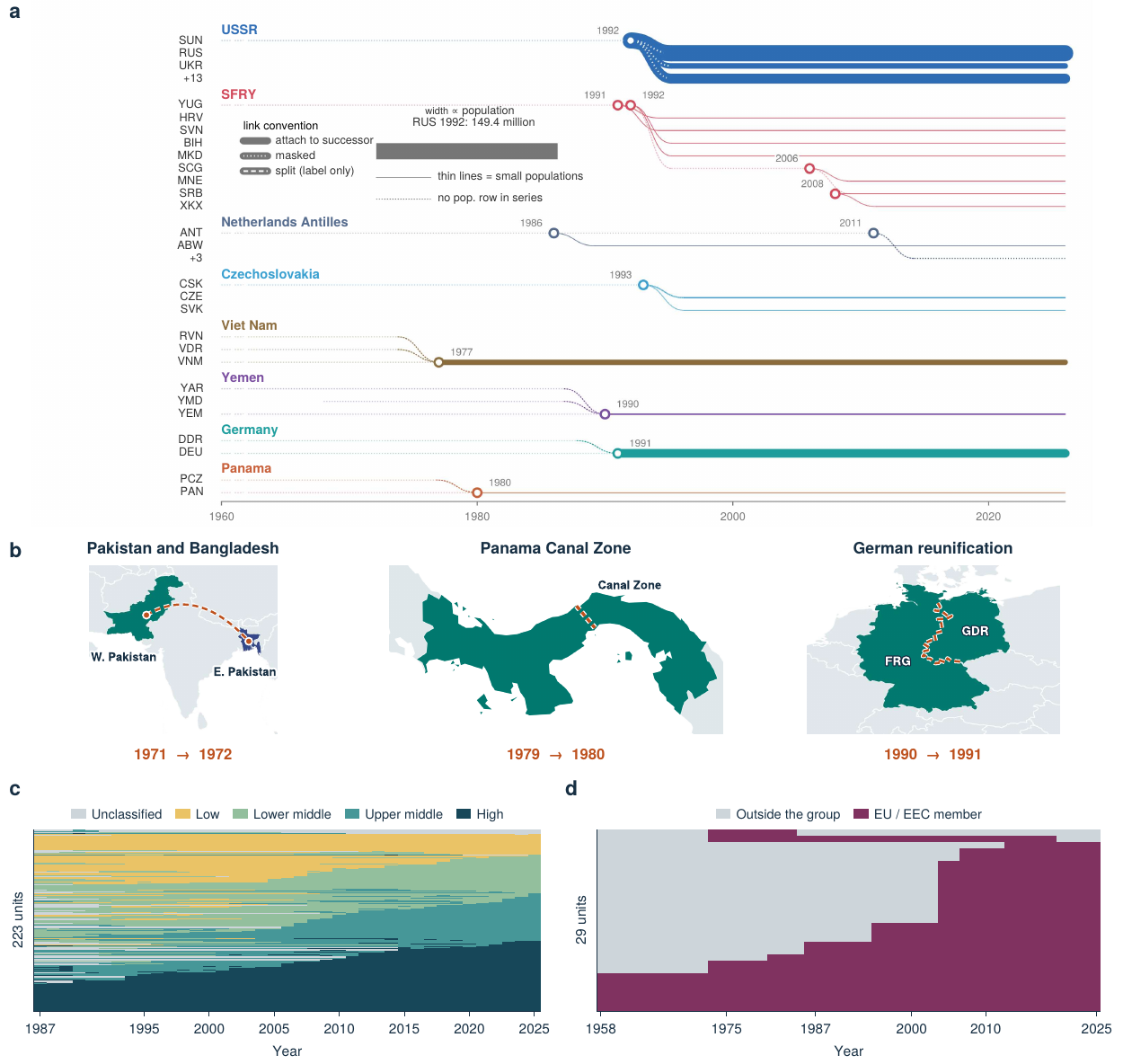}
\caption{\textbf{Territorial changes and group membership.} \textbf{a}, Years mark annual assignments under the 1 July rule. \textbf{b}, Fills show outcomes on modern outlines. Orange dashes link Pakistan's two wings (West and East Pakistan) before Bangladesh's independence (16 December 1971), locate the Canal Zone schematically at transfer (1 October 1979), and approximate the FRG/GDR divide before German reunification (3 October 1990) using modern state boundaries. Year pairs bracket each change in the annual record. \textbf{c,d}, Grey indicates unclassified World Bank income years (1987--2025) or EEC/EU non-membership (1958--2025, including Greenland).}\label{fig:units_time}
\end{figure}

Because political borders change, each country or territory is tracked as a sequence of dated boundary versions (271 epochs in total) that record territorial rather than purely constitutional changes. To avoid double-counting during transition years, each calendar year is assigned to whichever state held the territory on 1 July. Under this rule, the transfer of the Panama Canal Zone on 1 October 1979 starts a new annual version of Panama in 1980, and the United Kingdom's exit from the European Union on 31 January 2020 ends its EU membership after 2019. In all, we document 39 historical territorial transitions (Fig.~\ref{fig:units_time}), tagging how each source reports across the change (attached to a successor, split by population, or masked) without modifying raw observations. Historical state codes follow the Gleditsch--Ward and Correlates of War lists~\cite{gleditschward1999,cow_states}, with transition dates cross-checked against Wikidata~\cite{wikidata}.

At the international-group level (\texttt{LP}), 54 of 56 defined partitions are populated, covering 973 groups and 12,844 dated membership records. These span the IAMC R5 and R10 macro-regions and the native regional definitions of seven integrated-assessment models (WITCH, REMIND-MAgPIE, MESSAGEix-GLOBIOM, IMAGE, GCAM, AIM, and COFFEE)~\cite{iamc2026}, UN M49 geographical groupings~\cite{unsd_m49} (encoded as membership facts without redistributing the UN reference table), annual World Bank income groups, current UN-OHRLLS LDC, LLDC, and SIDS lists, and EEC/EU membership from 1958 to 2025 (Fig.~\ref{fig:units_time}). Within any single partition, countries nest cleanly inside the globe, while different partitions overlap to offer alternative policy or modelling groupings of the same countries.

\subsection{Spatial backbone and coordinate references}

Our country and regional outlines come from geoBoundaries CGAZ v6.0.0~\cite{runfola2020}, filled in with public-domain Natural Earth polygons~\cite{naturalearth} where units are missing. We apply 73 version-controlled edits aligned with UN General Assembly or Security Council resolutions and UN M49 conventions, and place the 16 territories without a UN statistical assignment in the separate disputed layer. Because national and subnational boundary files are digitised independently, their coastlines do not always line up. We therefore repair each regional polygon~\cite{shapely_geos}, clip it to its parent country, and keep any leftover coastal slivers in a remainder unit (\texttt{<ISO3>\_\_l2\_rest}) so that subdivisions tile their country completely. Across all 207 subdivided countries, clipped regions plus remainders match their parent country's area to within $1.39\times10^{-13}$ in WGS84. The 50 km and 12 nm coastal bands are built separately by buffering inward from each country's exterior coastline.

Different spatial steps require different geometric properties, so we match the coordinate system to each operation. Boundaries are stored in standard latitude--longitude coordinates (WGS84, \texttt{EPSG:4326}), planar areas and lengths are measured in an equal-area cylindrical projection (\texttt{EPSG:6933}), gridded intersections are computed analytically on an equal-area authalic cylinder, 1 km population weights use World Mollweide (\texttt{ESRI:54009}) to match GHS-POP, and maps in this paper use Equal Earth~\cite{savric2019} or Robinson projections.

Two open-licence constraints also shape how boundaries are handled. First, no CC BY-compatible historical boundary dataset exists (CShapes 2.0~\cite{schvitz2022} is non-commercial), so all gridded statistics are computed on present-day borders and flagged accordingly. Second, because several national CGAZ outlines carry share-alike terms (ODbL or CC BY-SA), we omit the polygons from the CC BY 4.0 Zenodo deposit and instead provide a deterministic geometry recipe pinned to the exact CGAZ commit so users can reconstruct them locally.

\subsection{Exact gridded aggregation and dual weighting}

\begin{figure}[!htb]
\centering
\includegraphics[width=\linewidth,height=0.76\textheight,keepaspectratio]{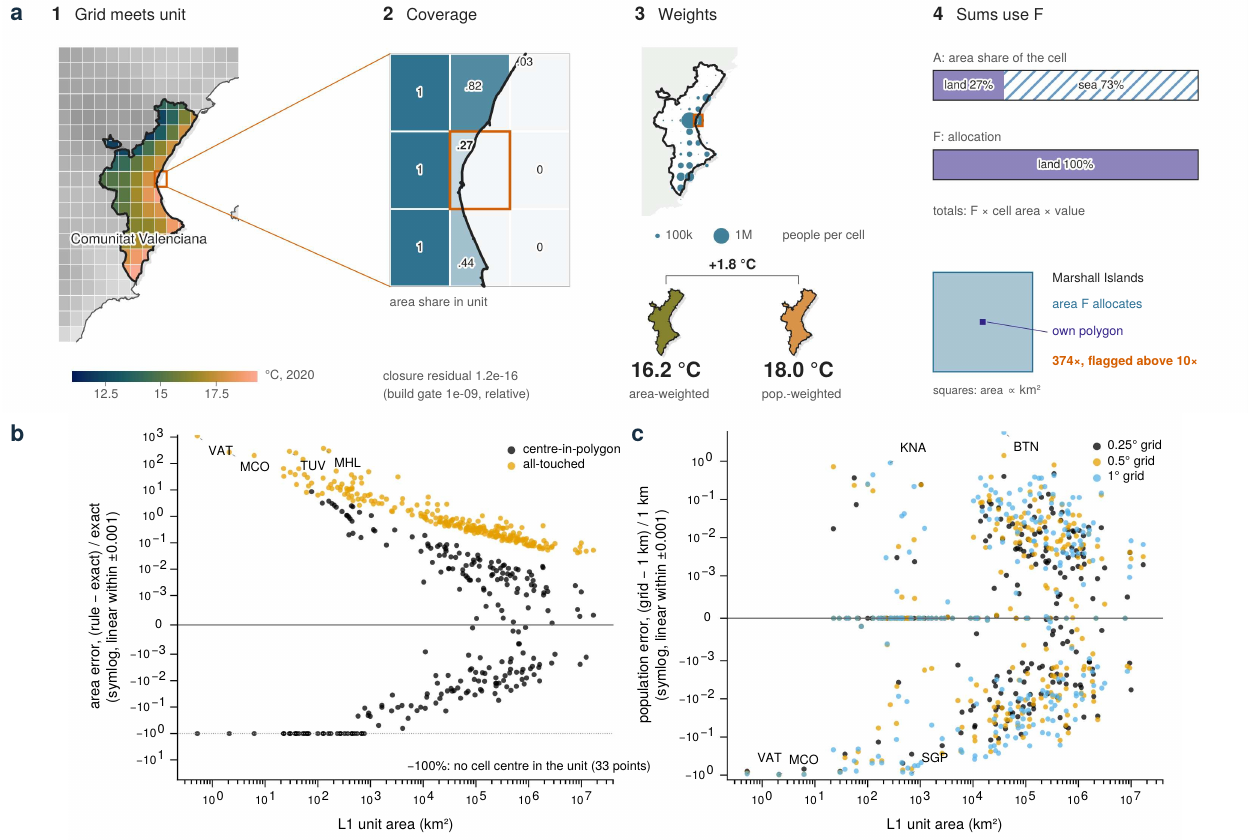}
\caption{\textbf{Coastal cells and aggregation error.} \textbf{a}, Comunitat Valenciana covers 27\% of the coastal cell. The centre rule assigns it 0\% of the cell and the all-touched rule assigns it 100\%, whereas the exact allocation gives the region the full extensive total because it contains all the cell's land. \textbf{b}, Area errors relative to exact intersection (244 units, R6). \textbf{c}, Population errors from coarse area shares relative to 1 km GHS-POP intersections (238 units, R7).}\label{fig:scales_engine}
\end{figure}

To aggregate multi-decadal rasters quickly and consistently, we compute sparse polygon--cell weight matrices once per grid geometry and reuse them across every field on that grid (Fig.~\ref{fig:scales_engine}). Cell areas are evaluated analytically on the authalic cylinder ($x=\text{lon}$, $y=\sin\phi_{\rm authalic}$), and fractional overlaps between polygons and grid cells are computed with \texttt{exactextract}~\cite{exactextract}. Each gridded variable belongs to a fixed aggregation class that determines which summary statistics are released (Table~\ref{tab:agg_classes}). Where averages apply, \texttt{mean\_aw} weights grid cells by land area, whereas \texttt{mean\_pw} weights eligible exposure variables by residential population.

\begin{table}[!htbp]
\centering
\caption{Gridded variable aggregation classes and released summary statistics. Population-weighted means (\texttt{mean\_pw}) are released from 1975 onward where human exposure weighting applies. Spatial dispersion (\texttt{std\_aw}) measures within-unit heterogeneity rather than measurement uncertainty.}\label{tab:agg_classes}
\small
\begin{tabularx}{\linewidth}{lX}
\toprule
\textbf{Aggregation class} & \textbf{Released statistics} \\
\midrule
Extensive (amounts) & \texttt{sum}, \texttt{valid\_frac} \\
Density or flux & \texttt{mean\_aw}, \texttt{mean\_pw}, \texttt{valid\_frac}; \texttt{total} where unit integrates to an extensive quantity \\
Intensive state & \texttt{mean\_aw}, \texttt{mean\_pw}, \texttt{std\_aw}, \texttt{min}, \texttt{max}, \texttt{valid\_frac} \\
Fraction or share & \texttt{mean\_aw}, \texttt{std\_aw}, \texttt{min}, \texttt{max}, \texttt{valid\_frac} \\
Index & \texttt{mean\_aw}, \texttt{mean\_pw}, \texttt{std\_aw}, \texttt{min}, \texttt{max}, \texttt{valid\_frac} \\
Categorical one-hot & class share (\texttt{mean\_aw}), \texttt{class\_area\_km2}, \texttt{valid\_frac} \\
\bottomrule
\end{tabularx}
\end{table}

Extensive quantities such as population, built volume, and emissions need special care along coastlines, where grid cells straddle land and sea. We allocate the full value of each coastal cell across the land units intersecting it in proportion to their land area $a_{uc}$ within cell $c$, using $F_{uc}=a_{uc}/\sum_{u'}a_{u'c}$ so that shares sum to one. This treats gridded totals as land-based, meaning that genuinely offshore activity in mixed coastal cells (such as shipping or offshore extraction) is attributed to the neighbouring land unit. Purely marine cells are routed to an ocean bucket so that land and ocean together recover the global grid total (see Technical Validation). Whenever coastal allocation inflates a unit's effective area to more than ten times its true land area (as happens on small oceanic atolls), the resulting sum is flagged (\texttt{allocation\_exceeds\_area}).

Population weights are built from all twelve 1 km GHS-POP R2023A epochs covering 1975--2030~\cite{schiavina2023,pesaresi2024}. Rather than downscaling from coarser grids, we sum native 1 km population counts directly inside each polygon--cell intersection in Mollweide before assembling weights onto coarser target grids, preserving coastal and urban concentrations. Years between the five-year epochs are interpolated linearly and flagged as interpolated, while years from 2021 onward are flagged as projected; because 1975 is the earliest epoch, population-weighted series begin there. Clipped subdivisions and coastal remainders recover parent country populations exactly, leaving only 0.69\%--0.75\% of global population unassigned along coastlines (well below our 1\% build limit). Because gridded inputs contain missing cells, we track valid coverage separately by land area and, for population-weighted means, by population. Estimates at the country, regional, and coastal levels require at least 50\% valid coverage: units between 50\% and 90\% are flagged as partial, while those below 50\% are withheld from the panel and recorded only in a coverage log. World and international-group roll-ups enforce a stricter 90\% threshold, using present-day membership for geographical and IAM partitions and dated membership for the EU and World Bank income groups.

\subsection{Multi-source data streams}

The panel combines five families of open data: 11 gridded or point-based sources (two delivery routes for ERA5 plus WorldTensor, GISTEMP, HadCRUT5, NOAAGlobalTemp, GPCP, CEDA drought indices, RESOLVE Ecoregions, OurAirports, and GRIP4) and 69 tabular repositories.

\textbf{ERA5 annual statistics.} Sixty-eight continuous single-level variables for 1940--2025 are drawn from Copernicus CDS and Destination Earth's Earth Data Hub~\cite{c3s_era5_monthly}. Complete calendar years are aggregated by averaging the 12 monthly means equally for state variables and summing across months for fluxes. We also apply Stull's formulation~\cite{stull2011} to monthly grid fields to derive annual (\texttt{tw}) and hottest-month (\texttt{tw\_max}) wet-bulb temperatures. Because Stull's empirical fit is nonlinear and calibrated for roughly $-20$ to $50\,^{\circ}$C and 5--99\% relative humidity, values computed from monthly means understate sub-monthly extremes and are least reliable in very cold cells. ERA5 outputs are released annually (excluding coastal bands), with monthly polygon aggregates kept only as intermediate build steps. Instead, the monthly panel directory holds FAOSTAT and World Bank GEM series at the country and group levels.

\textbf{WorldTensor layers.} Of WorldTensor's 757 global $0.25^\circ$ fields~\cite{rodriguezpardo2026}, 742 can be meaningfully aggregated to polygons. After removing seven fields that failed upstream quality checks, 398 enter \texttt{core}, 11 factor-scaled extensive layers enter \texttt{extended}, and 326 fields superseded by native sources are kept in \texttt{validation\_only}.

\textbf{Historical climate.} Coarse historical climate grids ($2.0^\circ$--$5.0^\circ$) from NASA GISTEMP~\cite{lenssen2019}, Met Office HadCRUT5~\cite{morice2021}, NOAA GlobalTemp~\cite{vose2021}, and GPCP precipitation~\cite{adler2018} are processed alongside the CEDA high-resolution SPEI drought indices~\cite{vicenteserrano2010spei,gebrechorkos2023}. Because polygon-aggregated temperature anomalies cover land only, we also include three native land-plus-ocean global mean surface temperature (GMST) series at \texttt{L0}.

\textbf{Ecology and infrastructure.} From RESOLVE Ecoregions 2017~\cite{dinerstein2017}, we derive area shares for 14 biomes and eight realms, plus unclassified and uncovered shares for each classification (26 layers). We compute six counts from OurAirports points~\cite{ourairports2026}, using a 12 nm geodesic coastal snapping tolerance. We derive road length from GRIP4 road density and land area on a 5-arcminute grid~\cite{meijer2018}.

\textbf{Tabular and native global series.} Sixty-nine open-licence tabular sources cover macroeconomics, trade, demography, energy, agriculture, emissions, health, education, poverty, governance, and research, including World Bank WDI and PIP~\cite{worldbank_wdi,worldbank_pip}, Maddison~\cite{bolt2024}, Penn World Table~\cite{feenstra2015}, FAOSTAT~\cite{faostat}, USDA PSD~\cite{usda_psd}, Global Carbon Budget~\cite{gcp2025}, OWID CO$_2$~\cite{owid_co2}, US Census Bureau IDB~\cite{uscb_idb}, Eurostat~\cite{eurostat_regional}, OECD Regional Statistics~\cite{oecd_regional}, CEPII BACI~\cite{gaulier2010}, and OpenAlex~\cite{priem2022}. Together with the three GMST companions, ten global repositories supply 35 native \texttt{L0} series spanning NOAA GML greenhouse gases~\cite{noaa_gml}, IGCC radiative forcing~\cite{forster2024}, solar irradiance, ocean heat content, sea level, climate indices, and GloSSAC stratospheric aerosols~\cite{thomason2018}.

\subsection{Dataset harmonisation}

All gridded and tabular observations share a single 17-column format: 14 key columns identifying the unit, period, variable, and demographic or statistical qualifiers, followed by the numeric value, standardised quality flags from a closed 35-token vocabulary, and any original publisher flag. Aggregates are computed in 64-bit precision and stored as 32-bit floats (about seven significant digits). Tabular inputs are read from checksummed snapshots, matched to canonical units through exact lookup tables and audited overrides, and converted to standard physical units with \texttt{pint}~\cite{pint}, while each monetary price base (such as 2011 or 2021 international dollars, or 2015 US dollars) is kept strictly non-convertible. Automated checks strip upstream forecasts from historical series, reject physically impossible values across 38 concepts (129 variables), and flag soft-bound outliers (16 concepts) and back-casts onto present-day borders without modifying their values. For rows predating a country's recorded start date, we distinguish records that overlap a reported ancestor (\texttt{territory\_\allowbreak before\_unit}, excluded from sums) from distinct additive territories (\texttt{separate\_\allowbreak before\_unit}).

Subnational tabular datasets such as Eurostat and OECD Regional Statistics publish their own regional codes (NUTS and OECD TL) rather than geoBoundaries identifiers. To avoid relying on non-commercial GISCO boundary files, we match those codes directly to CGAZ first-order regions. Across 51 of the 61 coded jurisdictions, 1,346 exact matches resolve to 933 distinct subdivisions (because multiple code vintages and systems can point to the same region), while the original publisher codes are preserved alongside each row. Rolling country-level tabular data up to international groups and the globe requires knowing whether each indicator can be summed, averaged, or neither. We therefore assign an explicit rule to every tabular variable--frequency pair (18,397 in all): 9,151 additive totals are summed, 1,528 rates are averaged using denominator-matched weights, and 7,718 indices, bounds, or unmatched ratios are not aggregated (including 1,875 conservative defaults withheld until reviewed). Within undated geographical and IAM partitions, 561 audited rules route dissolved historical states through their successors and flag any group affected by a split across regions. A group-year is released only when reporting countries cover at least 90\% of the group's reference population or land area, with incomplete or purely publisher-imputed groups flagged accordingly. Every source is reviewed for licensing before ingestion. Restricted third-party rows are stripped during parsing, and only open Tier-A sources enter the CC BY 4.0 release; share-alike Tier-B inputs can be rebuilt locally, while non-redistributable Tier-C inputs are excluded from the deposit. Indicators are then placed into release tiers. Although Matrioskale never fills missing values in \texttt{core}, individual observations there can still carry a publisher's imputation flag (\texttt{source\_imputed}), and heavily imputed series (such as FAOSTAT indicators with more than half their unit rows imputed) are moved to \texttt{extended}. Finally, to give users a manageable entry point, a deterministic greedy selection routine identifies a regionally balanced starting subset of 1,390 indicators (1,355 country series plus 35 native global series, unmodified).

\textbf{Use of AI assistance.} AI assistants were used to help write the pipeline code and to draft and edit parts of the text (Claude, Anthropic), and to help with the figures (ChatGPT, OpenAI; Gemini, Google), which are drawn by code from the data. The authors reviewed and verified all code, results, figures and text, and take full responsibility for them.

\section{Data Records}

The Matrioskale v1.0 deposit~\cite{matrioskale_zenodo} totals 4.6 GB: 3.1 GB for the Hive-partitioned observation panel (1.85 GB annual \texttt{L2}, 433 MB \texttt{L1}, 655 MB \texttt{LP}, and 16 MB \texttt{L0}) plus 1.5 GB for the separate validation benchmark archive. The principal coverage window is 1850--2025, although sparse Maddison estimates begin in year 1 and solar irradiance in 1610. A few indicators also extend beyond that window: the dictionary lists 48 annual and 28 monthly indicators extending into 2026, but without any assurance of full-year coverage. The 1.1 MB variable dictionary (\texttt{variables.parquet}) lists indicators, units, provenance, and temporal spans, so users can filter partitions before downloading or reading observations.

\textbf{Counting indicators and observations.} An indicator is one distinct identifier, so the 19,137 indicators in Table~\ref{tab:release_inventory} can be recovered by counting the distinct \texttt{variable\_id} values in the \texttt{core} and \texttt{extended} tiers of \texttt{variables.parquet}. Because one indicator can have several dictionary entries, the counts differ: \texttt{era5\_t2m\_mean}, for example, is one indicator with six annual country-level dictionary entries. Each observation, in turn, is identified by a 14-column key.

\noindent\begin{minipage}{\linewidth}
\textbf{Directory layout and metadata.} Compressed Parquet files~\cite{apache_arrow} are partitioned by frequency, level, domain, and source. Annual country files follow this pattern:

{\footnotesize
\begin{verbatim}
panel/annual/level=l1/domain=<domain>/source=<prefix>/part-<00000>.parquet
\end{verbatim}
}
Three accompanying tables describe the units: \texttt{units.parquet} identifies them, \texttt{unit\_versions.parquet} records their boundary epochs, and \texttt{lp\_memberships.parquet} holds dated group memberships.\par
\end{minipage}

\begin{table}[!htbp]
\centering
\caption{Matrioskale v1.0 release inventory by spatial level and tier (80 Tier-A sources, 28 populated domains, 70 families, 2,630 concepts; mainly 1850--2025). Monthly rows comprise FAOSTAT and World Bank GEM series only; ERA5 is released as annual statistics.}\label{tab:release_inventory}
\small
\begin{tabularx}{\linewidth}{lXrrr}
\toprule
Layer / Level & Scope and units & Annual rows & Monthly rows & Static rows \\
\midrule
\multicolumn{5}{l}{\textit{Panel observations by spatial level (all variables)}} \\
\texttt{l0} & Globe (\texttt{WLD}; includes 35 native global series) & 311,415 & --- & 436 \\
\texttt{lp} & 54 populated partitions (973 policy/IAM groups) & 390,430,023 & 1,737,526 & 397,441 \\
\texttt{l1} & 260 versioned countries and territories (11 historical) & 111,246,377 & 662,414 & 103,318 \\
\texttt{l2} & 3,205 geoBoundaries ADM1 + \texttt{\_\_l2\_rest} / NUTS--TL & 689,635,586 & --- & 1,569,617 \\
\texttt{coastal\_50km} & Geodesic 50 km coastal band per \texttt{L1} & 17,033,321 & --- & 68,828 \\
\texttt{coastal\_12nm} & Geodesic 12 nm coastal band per \texttt{L1} & 16,970,204 & --- & 67,412 \\
\texttt{disputed} & 16 unassigned disputed territories & 2,976,604 & --- & 6,681 \\
\midrule
\multicolumn{5}{l}{\textit{Accounting type}} \\
Indicator IDs & Distinct variables in the panel & \multicolumn{3}{r}{19,137 (plus 326 validation-only IDs)} \\
Dictionary slices & One per ID, frequency, statistic, and level & \multicolumn{3}{r}{53,277 panel + 9,594 validation-only} \\
Selection candidates & Tabular variable--frequency pairs & \multicolumn{3}{r}{18,397 screened, 10,763 eligible} \\
Observation rows & Full keys across levels and frequencies above & \multicolumn{3}{r}{1,233,217,203} \\
\midrule
\multicolumn{5}{l}{\textit{Release tiers and entry subset}} \\
\texttt{core} & May include publisher-imputed observations & \multicolumn{3}{r}{17,622 indicators (49,315 dictionary rows)} \\
\texttt{extended} & Imputation-based or factor-scaled series & \multicolumn{3}{r}{1,515 indicators (3,962 dictionary rows)} \\
\texttt{selection} & Regionally balanced entry subset (+ 35 native \texttt{L0}) & \multicolumn{3}{r}{1,390 indicators (core entry set)} \\
\bottomrule
\end{tabularx}
\end{table}

\begin{figure}[!htbp]
\centering
\includegraphics[width=\linewidth,height=0.76\textheight,keepaspectratio]{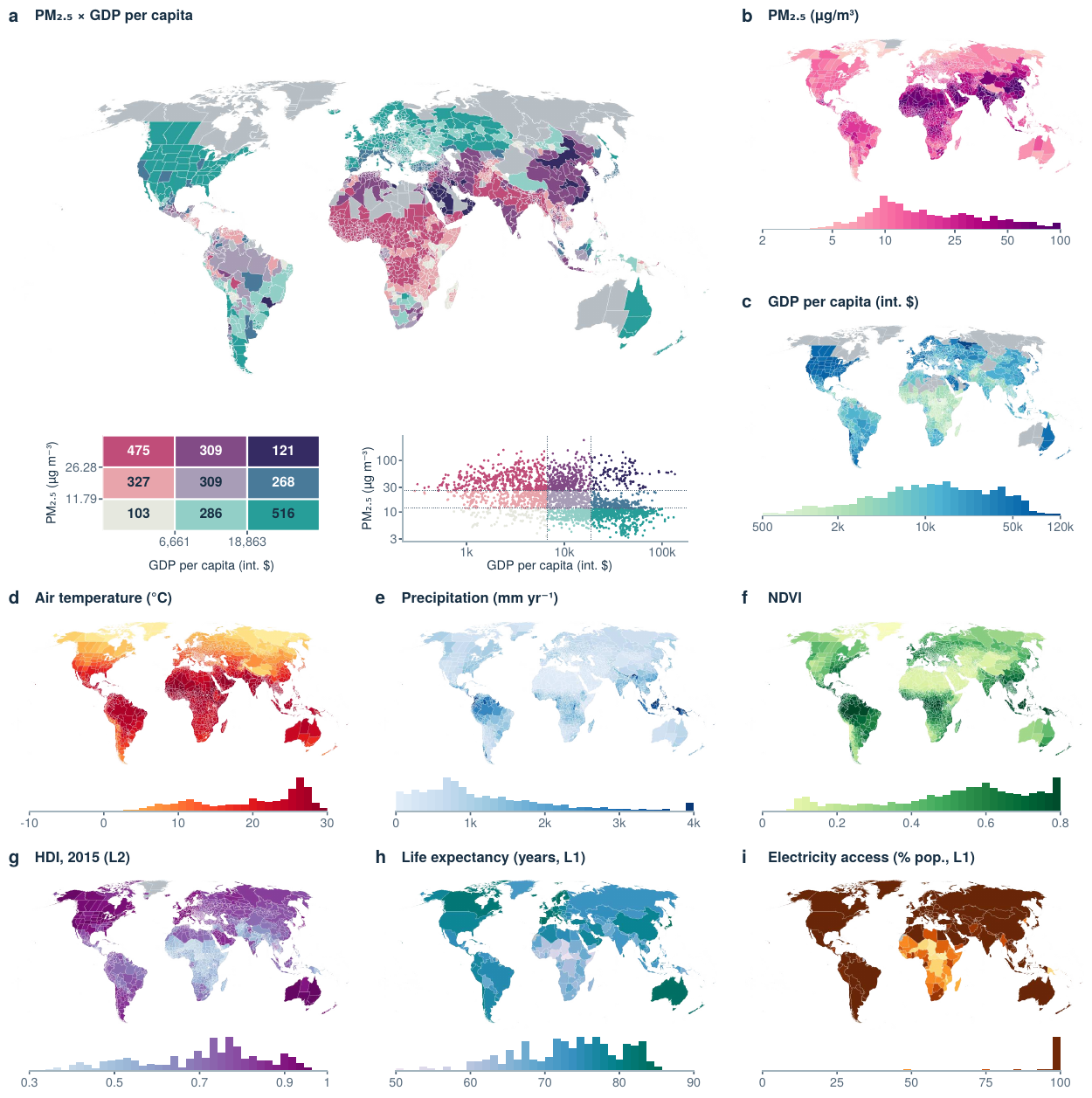}
\caption{\textbf{Representative data from Matrioskale.} \textbf{a}, Terciles of population-weighted PM$_{2.5}$ and GDP per capita across 2,714 matched regions in 2022; the key counts regions, and the scatterplot uses log axes. \textbf{b,c}, Pollution and GDP per capita (2017 international dollars) on separate logarithmic scales. \textbf{d--f}, Area-weighted temperature, precipitation, and NDVI. \textbf{g}, Population-weighted HDI for 2015 (all other maps show 2022); WorldTensor models regional income and HDI. \textbf{h,i}, National WDI life expectancy and electricity access. Grey marks missing data, and histogram end bins include outliers.}\label{fig:gallery}
\end{figure}

Because Matrioskale preserves explicit missingness, the geographic sample of any multivariate analysis depends on the joint availability of its inputs. In 2022, for instance, 3,193 regions have a population-weighted PM$_{2.5}$ estimate, whereas pairing PM$_{2.5}$ with regional GDP per capita narrows the matched sample by 479 regions to 2,714 (Fig.~\ref{fig:gallery}a--c). By contrast, each single-variable map retains every available unit at its level, excluding only coastal remainders and one subdivision with zero area after clipping (Kaafu, Maldives), which leaves 3,204 eligible \texttt{L2} polygons.

\section{Technical Validation}

We organise the validation in five layers, which Table~\ref{tab:validation_summary} summarises by distinguishing checks that halt the build on failure from diagnostics and illustrative analyses. Where sources disagree, we retain the discrepancy rather than resolving it, so that users can assess its implications themselves. 

\begin{table}[!htb]
\centering
\caption{Validation summary across all five layers. Gating checks block release upon failure, diagnostics document cross-method or cross-source differences, and illustrative checks illustrate multiscale patterns.}\label{tab:validation_summary}
\fontsize{8.5}{10}\selectfont
\setlength{\tabcolsep}{3.5pt}
\begin{tabularx}{\linewidth}{@{}l>{\raggedright\arraybackslash}p{67pt}>{\raggedright\arraybackslash}p{104pt}>{\raggedright\arraybackslash}Xl@{}}
\toprule
Layer & Study / Gate & Scope & Headline result & Role \\
\midrule
1. Internal closure & Gridded mass & WorldTensor / ERA5 $F$ & $|\Sigma\text{L1}+\text{disp}+\text{\_ocean}-\text{grid}| = 1.2\times 10^{-16}$ (gate $10^{-9}$) & Gating \\
 & L2--L1 tiling & 207 subdivided \texttt{L1} & Max relative area miss $1.4\times 10^{-13}$ (WGS84) & Gating \\
 & Population closure & 12 GHS-POP epochs & Unassigned residual 0.69\%--0.75\% (gate $<1\%$) & Gating \\
 & Tabular \texttt{WLD} sum & 90,410 released rows & 0 failures at $10^{-6}$ relative tolerance & Gating \\
 & R8 / R9 engine & 409 vars / 10 vars & R8: 389/409 $\le 10^{-6}$ (worst $3.6\times 10^{-5}$; medians $1.6\times 10^{-8}$ means, $4.7\times 10^{-8}$ sums); R9 max $3.9\times 10^{-8}$ & Diagnostic \\
 & Write \& bounds & Full panel & 0 hard-bound violations (129 vars) & Gating \\
\midrule
2. Methodology & R1 aw vs.\ pw & 419 gridded fields & Median $|z| = 0.34$; 15 variables $> 1\sigma$ & Diagnostic \\
 & R6 / R7 sensitivity & 244 / 238 \texttt{L1} units & Centre 1.7\% (33 dropped) \& touched 44\%; res.\ 0.28\%--1.5\% & Diagnostic \\
\midrule
3. Benchmarks & R2 / R3 vs.\ WDI & 189 (3-way) / 215 \texttt{L1} units & GHS-POP med.\ 2.0\% (GPW 11.3\%); area med.\ 1.9\% (GRL $5.25\times$, ice sheet) & Diagnostic \\
 & R4 CRU vs.\ ERA5 & 242 \texttt{L1} (1950--2024) & CRU minus WorldTensor ERA5: temp. $+0.26\,^\circ\text{C}$, $r=0.91$ and precip. $-0.49\%$, $r=0.66$ & Diagnostic \\
 & R5 CO$_2$ vs.\ GCB & 212 \texttt{L1} units (2020; 213 GCB countries in the world sum) & GCB world sum identity $+0.0$ Mt; ODIAC med.\ 45.4\% (28.7\% $\ge 1$ MtC) & Diagnostic \\
 & R16 DOSE / Kotz & 341 (of 1,660 DOSE) / 291 \texttt{L2} regions & OECD TL2 GDP 91.1\%, pop 99.4\% within 10\%; Kotz (ERA5-derived) near 1:1 across 291 \texttt{L2} & Diagnostic \\
3. Reconciliation & Publisher totals & 122.4k L2 / 36.0k L0 / 3.2k LP & Missing members, gap-filling, and 10,416 rows left unexplained by the cause rules & Diagnostic \\
\midrule
4. Temporal & R12 events & 15 shocks + 44 nulls & 12/15 pass, 0 fail, 3 no data; null false-positive rate 13.6\% & Diagnostic \\
 & R11 continuity & 53 slow-stock pairs & 0/8 headline jumps in predecessor mode and 6/42 in back-cast mode after deduplication & Diagnostic \\
\midrule
5. Multiscale & R13 Moran's $I$ & 79 IDs, 98 tests & 89/98 at nominal $p\le0.05$ (median $I=0.55$) & Diagnostic \\
 & Variance and correlation & L2, L1, LP, L0 annual & 44\% variance within countries (72\% emissions); Temp--HDI $\rho$: $-0.58 \to -0.10$ & Illustrative \\
\bottomrule
\end{tabularx}
\end{table}

\subsection{Layer 1: Internal accounting closure and build integrity}

\begin{figure}[!htb]
\centering
\includegraphics[width=\linewidth,height=0.76\textheight,keepaspectratio]{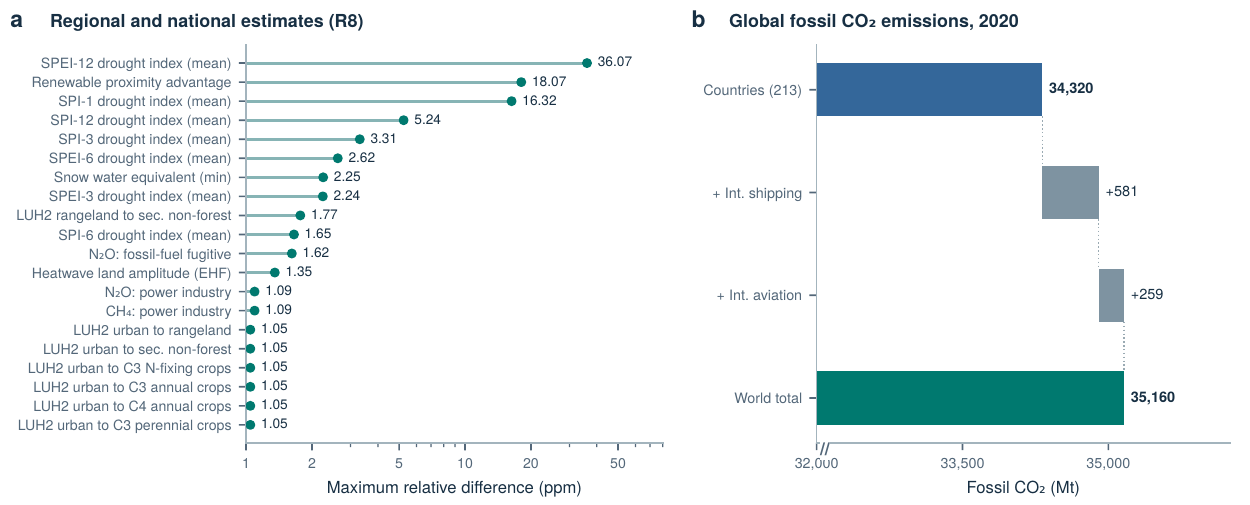}
\caption{\textbf{Reconciliation across scales.} \textbf{a}, The 20 of 395 gridded area-mean variables whose maximum relative difference between direct national means and regional reconstructions exceeded one part per million (R8; all 14 extensive sums agree within $1.05\times10^{-7}$). \textbf{b}, Adding international shipping and aviation to emissions from 213 countries recovers the 2020 global fossil CO$_2$ total (rounded Mt, axis starts at 32,000).}\label{fig:closure_benchmarks}
\end{figure}

The release build passed all five release-gating checks covering mass conservation, territorial coverage, population allocation, additive world totals, and record integrity. The first test of consistency across scales, R8, reconstructed national area means and sums from regional accumulators, including coastal remainders (Fig.~\ref{fig:closure_benchmarks}a). The largest relative errors were $3.6\times10^{-5}$ for means and $1.05\times10^{-7}$ for sums. Because coverage rules can withhold a region from the released rows, users who rebuild national values from released rows alone may obtain different results. R9 then isolates implementation differences by comparing the sparse matrix engine with an independent \texttt{EPSG:6933} calculation on identical inputs across 2,203 country rows.

We also compared our roll-ups with publisher-reported totals. Of 161,665 comparisons, 31,350 exceeded tolerance. Missing members explained 20,740 of these discrepancies, and regional roll-ups accounted for 10,239 of the 10,416 cases that the cause rules left unexplained. Tabular \texttt{WLD} and \texttt{LP} rows follow our own aggregation rules rather than the publishers', and we release the publisher totals in \texttt{validation/source\_aggregates/} so that users can inspect them. International transport illustrates why the scope of a total matters. The 2020 Global Carbon Budget fossil CO$_2$ total of 35,160 Mt includes 34,320 Mt from 213 countries plus international shipping (581 Mt) and aviation (259 Mt)~\cite{gcp2025}, so a sum over countries alone falls short of the published world total (Fig.~\ref{fig:closure_benchmarks}b).

\subsection{Layer 2: Sensitivity to raster method and exposure weighting}

Simple raster aggregation rules introduce substantial error: a cell-centre rule misses 33 small units entirely, while counting every cell that touches a polygon overstates its area (R6, Fig.~\ref{fig:scales_engine}). Allocating population by area also becomes less accurate as cells grow coarser (R7). We therefore intersect polygons directly with the 1 km population grid. Even with exact intersections, however, the choice of weights changes the quantity measured (R1, Fig.~\ref{fig:territory_vs_people}).

\subsection{Layer 3: Agreement across sources}

\begin{figure}[!htb]
\centering
\includegraphics[width=\linewidth,height=0.76\textheight,keepaspectratio]{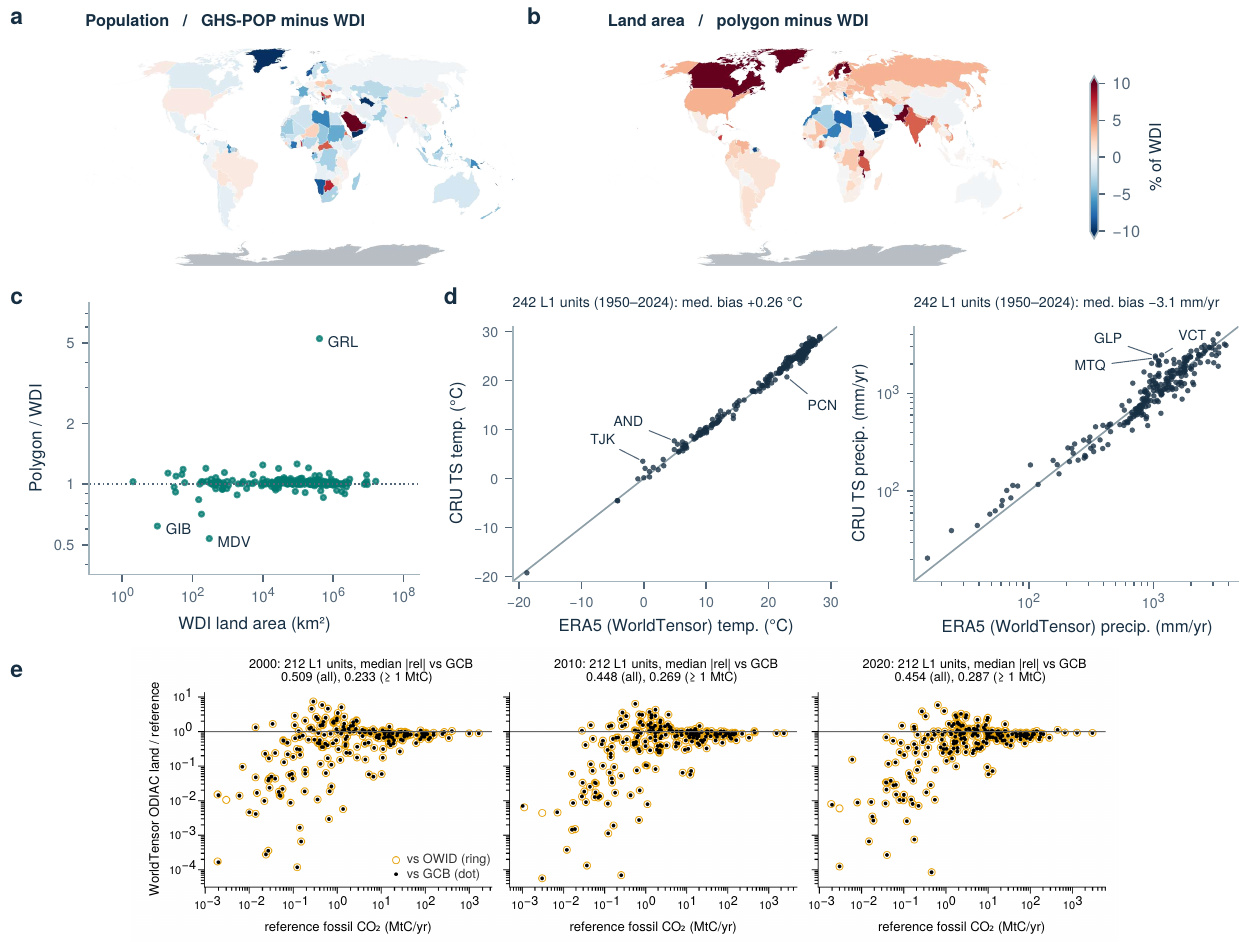}
\caption{\textbf{Agreement across sources.} \textbf{a,b}, GHS-POP population and polygon area minus WDI in 2020 as percentages of WDI (216 and 215 units, clipped at $\pm10\%$). \textbf{c}, Polygon-to-WDI area ratios for the same 215 units. \textbf{d}, CRU TS versus WorldTensor ERA5 means across 242 units over 1950--2024 (bias defined as CRU minus ERA5). \textbf{e}, ODIAC land emissions relative to Global Carbon Budget and OWID totals.}\label{fig:external_benchmarks}
\end{figure}

Comparisons against external datasets show that cross-source differences depend on both geography and accounting conventions (Fig.~\ref{fig:external_benchmarks}). In 2020, GHS-POP agreed more closely with WDI than WorldTensor GPW did across the same countries (R2). The largest land-area ratios occurred on small islands and in Greenland, where WDI excludes the ice sheet (R3). Annual CRU TS 4.09~\cite{harris2020} and WorldTensor ERA5 series tracked each other more closely for temperature than for precipitation (R4). For fossil CO$_2$ (R5), integrating ODIAC flux densities~\cite{oda2018} over land inherits the product's spatial disaggregation and coastal allocation. Differences were smaller among larger emitters, but users who need national totals should use the Global Carbon Budget series.
For subnational data, codes and geometry matched only 341 of 1,660 candidate DOSE regions~\cite{wenz2023} (R16). The OECD TL2 comparisons cover 4,934 GDP and 5,421 population region-years. Because European series share some Eurostat inputs, these comparisons are not fully independent, and because both datasets use shared ERA5 data, the comparison with Kotz et al.~\cite{kotz2022} tests only consistency. Among published benchmarks (R14), neither independent benchmark had a matching series. Of the 20 evaluable benchmarks, only one failed, because the 2019 OWID oil CO$_2$ country sum excludes international bunkers that are included in the world total.

\subsection{Layer 4: Historical continuity and temporal checks}

Across territorial transitions, persistent jumps in slowly changing stocks appeared in back-cast series around Pakistan (1972), Viet Nam (1977), Yemen (1990), and Germany (1991), whereas none appeared in predecessor series. This contrast should be read with care, because the two comparisons are not like for like: the samples differ after deduplication, and Germany alone contributes eight back-cast comparisons and no predecessor comparison, while four transitions lack tested headline series (R11). R12 checks ingestion and timing against known events. Some events are defined by the series used to detect them, such as El Ni\~no by the Oceanic Ni\~no Index, so these checks test ingestion and timing rather than providing independent evidence. Of the three tests with no data, two specified land-only temperatures for events defined by global land and ocean temperatures, and one lacked GDP coverage around the dissolution of the Soviet Union. As a control, the detector also flagged six of 44 null controls.

\subsection{Layer 5: Spatial and multiscale structure}

R13 describes spatial clustering in 2015. Across 79 indicators we ran 98 tests of Moran's $I$, a measure of spatial autocorrelation, at country or regional level. Of these, 89 met the nominal $p\le0.05$ threshold, compared with five after shuffling values among units, and the median observed $I$ was 0.55. Spatial clustering can also arise from shared grids and interpolation, so this diagnostic alone cannot establish accuracy.

\begin{figure}[!htb]
\centering
\includegraphics[width=\linewidth,height=0.76\textheight,keepaspectratio]{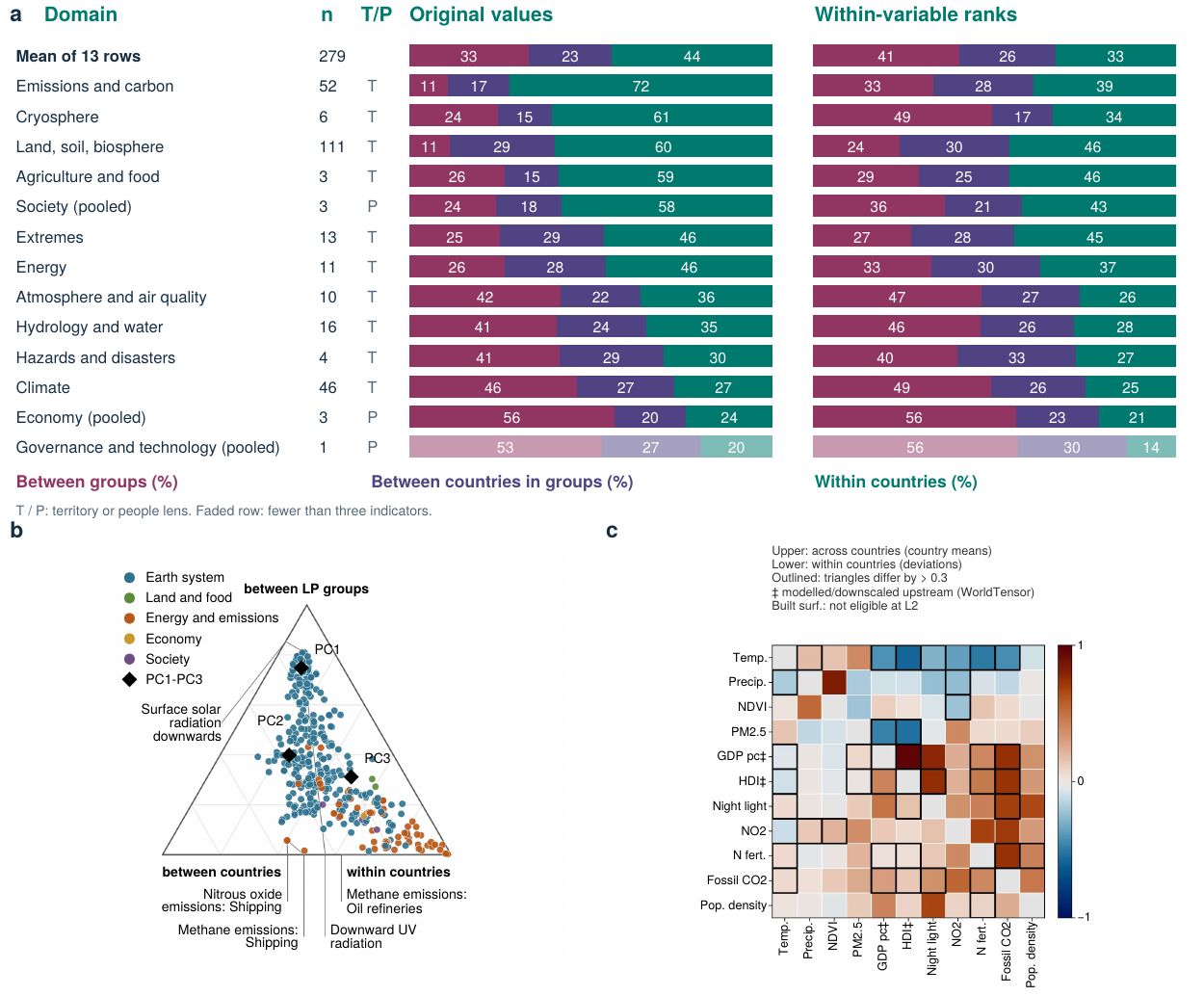}
\caption{\textbf{Variance and correlation across scales.} \textbf{a}, Variance shares on original values and within-variable ranks for each indicator's best-covered year in 2010--2020; T and P denote area and population weights, and the top row averages the 13 domain rows equally. \textbf{b}, Area-weighted variance shares for 2015 complete cases (dots) and three principal components (diamonds). \textbf{c}, Spearman correlations of country means (above diagonal) and pooled regional deviations (below diagonal); outlines mark differences exceeding 0.3 in magnitude, and WorldTensor models GDP and HDI ($\ddagger$). Each indicator pair uses its best-covered year in 2010--2020.}\label{fig:multiscale_structure}
\end{figure}

\noindent \textbf{How measured variation changes with scale.} The final layer illustrates how spatial resolution alters empirical patterns. We decompose variation across eligible variables into differences between IAM R10 macro-regions, between countries within a region, and between first-order subdivisions within a country (Fig.~\ref{fig:multiscale_structure}). We average equally across displayed domain rows on original scales (each row counts once regardless of its number of indicators, $n$ in Fig.~\ref{fig:multiscale_structure}a, so rows with few indicators are indicative). On this basis, 33\% of variance sits between IAM R10 groups, 23\% between countries within groups, and 44\% within countries; applying within-variable rank transformations lowers the mean within-country share to 33\%. Domains differ sharply in their characteristic scale: emissions and carbon vary mostly within countries (72\% on original values, 39\% on ranks), whereas climate varies mostly between macro-regions and between countries, with only 27\% within countries. Because these decompositions reflect one partition (IAM R10), first-order boundaries, specific weights, and available coverage, they serve as descriptive illustrations rather than universal constants. The companion ternary diagram uses complete-case 2015 area-weighted indicators covering at least 95\% of polygons at both \texttt{L1} and \texttt{L2}. Scale also changes correlations. Figure~\ref{fig:multiscale_structure}c compares correlations across country means with correlations across pooled regional deviations from those means. For 2020 temperature and 2010 HDI, Spearman's $\rho$ was $-0.58$ across 171 countries and $-0.10$ across 2,838 regional deviations. For GDP per capita and HDI, both measured in 2010, the corresponding values were $0.96$ (134 countries) and $0.41$ (2,230 regions). The samples differ, and countries with more eligible regions contribute more observations to the pooled correlations. WorldTensor models regional GDP and HDI and interpolates between anchor years. These descriptive comparisons therefore depend on sample composition, year, and source construction as well as scale.

\begin{figure}[!htb]
\centering
\includegraphics[width=\linewidth,height=0.76\textheight,keepaspectratio]{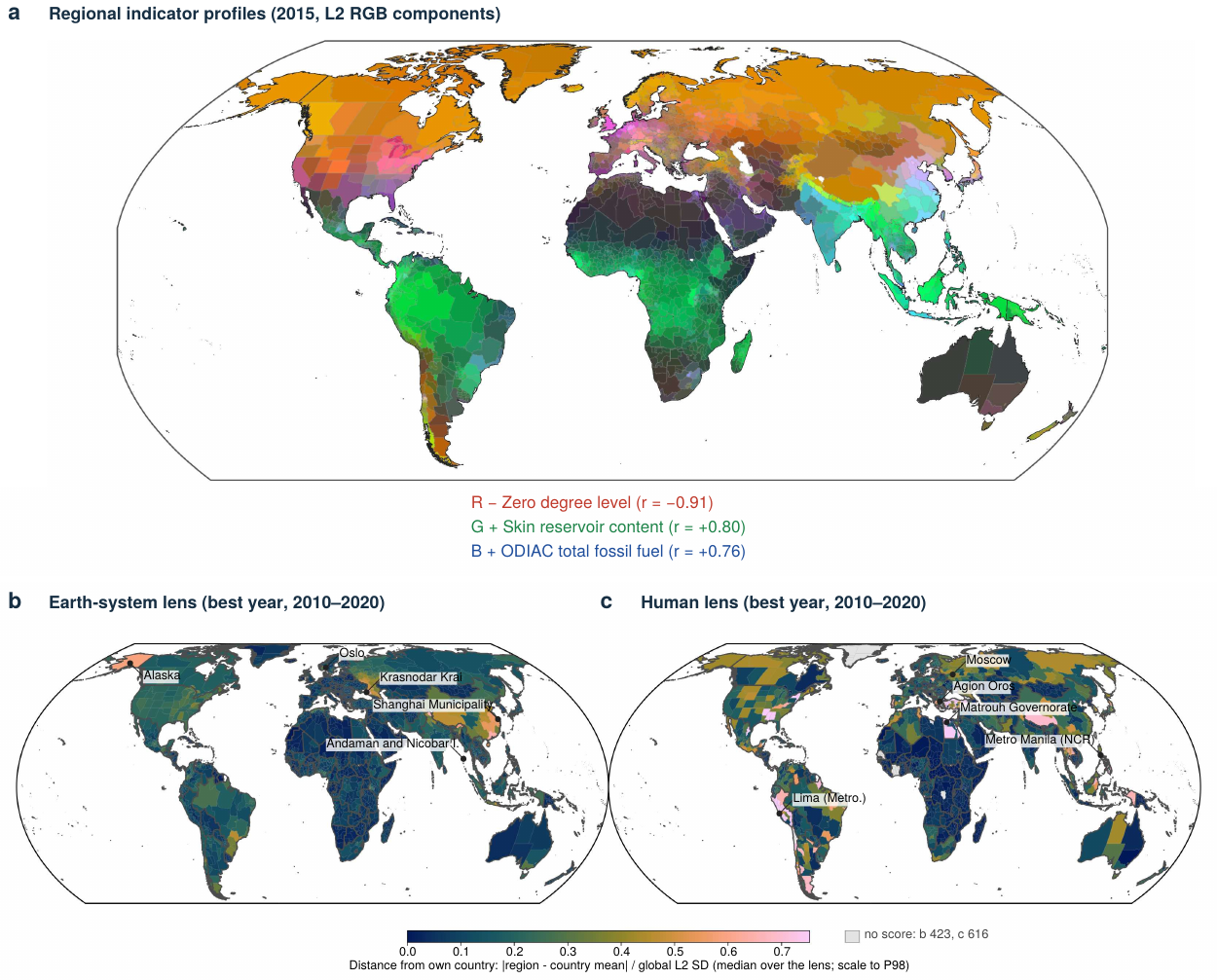}
\caption{\textbf{Regional profiles and national differences.} \textbf{a}, Colour is determined by three independent components of 2015 regional profiles. \textbf{b,c}, Earth-system and human indicators each use the field's best-covered year in 2010--2020, and colours show the domain-balanced weighted median of absolute differences from country means, standardised by each field's global regional standard deviation, capped at the 98th percentile. Of 3,412 subdivisions and remainders, 2,989 and 2,796 meet the respective thresholds ($\ge90\%$ country and $\ge80\%$ lens weight).}\label{fig:regional_profiles}
\end{figure}

\textbf{Regional profiles and departure from the national profile.} Beyond variance shares and correlations, regional profiles can be compared directly. A three-component regional embedding summarises how joint human and Earth-system profiles vary across subnational units in 2015, while two separate distance maps quantify how far each \texttt{L2} region departs from its own national mean on Earth-system versus human indicators (Fig.~\ref{fig:regional_profiles}). On the Earth-system lens, outlying regions include the Andaman and Nicobar Islands, Alaska, Krasnodar Krai, Shanghai Municipality, and Oslo; on the human lens, Agion Oros, Moscow, Matrouh Governorate, Lima (Metropolitan), and Metro Manila stand farthest from their national profiles. All three views are conditional on indicator availability and coverage.

\clearpage
\section{Usage Notes}

\textbf{Reproducing the comparisons.} The comparison in the Background can be reproduced in two steps. First, fetch the annual country data from the command line, and then set \texttt{MATRIOSKALE\_ROOT} to the directory that the command prints.
{\footnotesize
\begin{verbatim}
matrioskale data fetch --record 25092141 --levels annual_l1
\end{verbatim}
}
In Python, the code below selects the two weighting schemes and converts the temperatures from kelvin to degrees Celsius.
{\footnotesize
\begin{verbatim}
import matrioskale
df = matrioskale.load(level="l1", units="CAN", years=2020,
                      variables="era5_t2m_mean", stat=["mean_aw", "mean_pw"])
print(df.select("stat", (df["value"] - 273.15).round(1).alias("degC")))
\end{verbatim}
}
The area-weighted mean is $-3.6\,^\circ\mathrm{C}$ and the population-weighted mean is $7.1\,^\circ\mathrm{C}$, matching the values in the Background. Users who want to omit rows that the publisher flagged as imputed can pass \verb|exclude_flags=["source_imputed"]| to \texttt{matrioskale.load}, even with \verb|tier="core"|, although this filter cannot remove modelling that is embedded in the source. The default output is a Polars~\cite{polars} data frame, and R and DuckDB users can query the Parquet files directly.

\noindent
\textbf{Machine learning and econometrics.} Worked examples accompany the pipeline for these uses. In \path{examples/torch/}, \path{01_quickstart.py} masks missing values in the training loss, so that gaps in the panel do not enter the objective, and \path{04_nested.py} pairs countries with their regions using annual \texttt{L1} and \texttt{L2} data. Readers interested in multiscale aggregation can turn to \path{examples/jax/}, and those interested in panel regression and forecast reconciliation to \path{examples/applications/}.

\textbf{Using the panel.} We recommend \texttt{mean\_aw} for territorial conditions and \texttt{mean\_pw} for residential exposure, which is available from 1975. The companion statistic \texttt{std\_aw} measures spatial spread within a unit, not measurement error, and should not be read as an uncertainty estimate. Two flags deserve a check before analysis: \texttt{allocation\_exceeds\_area} marks coastal fluxes whose allocated area is inflated, and \texttt{low\_reliability} marks overlapping RESOLVE biome shares in \texttt{KEN} and \texttt{MYS}. When summing historical country records, users should exclude \texttt{territory\_before\_unit} rows, which overlap a reported ancestor, but retain \texttt{separate\_before\_unit} rows, which are distinct additive territories, and add \texttt{ATA} if the total should include Antarctica. Regional sums should be checked against published national totals, because the two can differ when coverage rules withhold a region. Finally, absent and null rows should both be treated as missing, monetary series should be deflated to a common price base because each price base is a distinct non-convertible dimension, and static data should be joined without a year key.

\textbf{Limitations.} Several limitations apply on how the panel should be interpreted. Historical borders are tracked only by tabular country series, whereas gridded and point values use present-day polygons, some of which include small slivers of overseas dependencies. Regional boundaries are unversioned, and Eurostat and OECD codes match only 933 of 3,205 subdivisions. Even in \texttt{core}, WorldTensor interpolates regional HDI and GDP per capita between anchor years, so users should check \texttt{temporal\_method} and provenance before interpreting correlations. Benchmark independence is also limited by shared national accounts: neither independent R14 benchmark matched, and population checks (R2, R7) cannot independently validate exposure. Uncertainty is rarely available, since publishers report it for only 77 core indicators (0.44\%, R15). Finally, the release supports area and population weights only, with the EU being the sole populated international-organisation partition.

\section{Data Availability}

Zenodo hosts Matrioskale v1.0 under CC BY 4.0~\cite{matrioskale_zenodo} at \url{https://doi.org/10.5281/zenodo.25092141}. The deposit excludes raw inputs and administrative polygons, but the geometry recipe reconstructs the polygons. Per-source licences are recorded in \texttt{sources.parquet} and \texttt{ATTRIBUTIONS.md}. The explorer at \url{https://matrioskale.eunice-erc.eu/} has separate display licences.

\section{Code Availability}

The MIT-licensed pipeline at \url{https://github.com/crp94/matrioskale-pipeline} runs in a pinned \texttt{pixi} environment with Python $\ge 3.12$, \texttt{doit}~\cite{doit}, \texttt{exactextract}~\cite{exactextract}, \texttt{pint}~\cite{pint}, Pandera~\cite{bantilan2020}, and Polars~\cite{polars}. To rebuild the panel with \texttt{scripts/hpc/rebuild.sh}, users must supply checksummed inputs at the specified vintages and stored raster accumulators.

\bibliography{bibliography}

\section*{Author contributions}

C.R.-P.\ conceived the project, designed the data model and harmonisation framework, implemented all processing pipelines, performed the validation analyses, and wrote the manuscript. M.T.\ supervised the project, provided scientific guidance, and reviewed the manuscript.

\section*{Competing interests}

The authors declare no competing interests.

\section*{Funding}

This work was supported by the European Research Council, ERC grant agreement number 101044703 (EUNICE), CUP D87G22000340006.

\end{document}


\thispagestyle{empty}
{\setlength{\parindent}{0pt}
\vspace*{-0.5cm}
{\sffamily\bfseries\footnotesize\color{accent}SUPPLEMENTARY INFORMATION}\\[0.25em]
{\color{accent}\rule{\linewidth}{1.2pt}}\\[0.7em]
{\raggedright\Large\sffamily\bfseries\color{ink}Matrioskale: a harmonised multiscale dataset of human and Earth systems across political jurisdictions\par}
\vspace{0.55em}
{\normalsize\sffamily\bfseries Carlos Rodriguez-Pardo$^{1,2,3*}$ and Massimo Tavoni$^{1,2,3}$\par}
\vspace{0.25em}
{\footnotesize\sffamily\color{muted}
$^1$Department of Management, Economics and Industrial Engineering, Politecnico di Milano, Milan, Italy\quad
$^2$RFF-CMCC European Institute on Economics and the Environment, Milan, Italy\quad
$^3$CMCC Foundation -- Euro-Mediterranean Center on Climate Change, Lecce, Italy\quad
$^*$carlos.rodriguezpardo.jimenez@gmail.com\par}
\vspace{0.7em}
{\color{rulegray}\rule{\linewidth}{0.5pt}}
\vspace{0.6em}

{\small\sffamily\bfseries\color{accent}Supplementary Methods}\\[0.25em]
{\footnotesize
\begin{tabularx}{\linewidth}{@{}l >{\raggedright\arraybackslash}X r@{}}
\tocrow{S1}{sec:si_schema}{Panel Schema, Flags and Dictionary}
\tocrow{S2}{sec:si_borders}{Border Versioning and Historical Partitions}
\tocrow{S3}{sec:si_geometry}{Geometry and Numerical Checks}
\tocrow{S4}{sec:si_rollup}{Tabular Aggregation and Indicator Selection}
\tocrow{S5}{sec:si_hpc}{Rebuild and ERA5 Verification}
\tocrow{S6}{sec:si_audit}{Source Licensing and Pipeline Audit}
\end{tabularx}}

\vspace{0.65em}
{\small\sffamily\bfseries\color{accent}Supplementary Tables}\\[0.25em]
{\footnotesize
\begin{tabularx}{\linewidth}{@{}l >{\raggedright\arraybackslash}X r@{}}
\tocrow{Table S1}{tab:si_schema}{Canonical 17-column panel schema (14 primary-key + 3 value/provenance columns)}
\tocrow{Table S2}{tab:si_flags}{Closed 35-token quality, boundary, weighting, and provenance flag vocabulary}
\tocrow{Table S3}{tab:si_partitions}{Summary of the 56 defined \texttt{LP} partitions (54 populated, 973 groups)}
\tocrow{Table S4}{tab:si_gates}{Gating invariants, numerical tolerances, and canonical v1.0 pass status}
\tocrow{Table S5}{tab:si_validation_full}{Complete R1--R16 validation studies and native cross-scale reconciliation metrics}
\tocrow{Table S6}{tab:si_audit}{Summary of the 562-source live licence audit and nine-area algorithmic audit}
\tocrow{Table S7}{tab:si_sources}{Complete catalogue of released Tier-A sources in Matrioskale v1.0}
\tocrow{Table S8}{tab:si_r15}{Publisher-reported uncertainty census across core variables (R15)}
\tocrow{Table S9}{tab:si_pairs}{Years and paired sample sizes for Figure 8c}
\tocrow{Table S10}{tab:applications}{Research applications and software entry points}
\end{tabularx}}

\vspace{0.65em}
{\small\sffamily\bfseries\color{accent}Supplementary Figures}\\[0.25em]
{\footnotesize
\begin{tabularx}{\linewidth}{@{}l >{\raggedright\arraybackslash}X r@{}}
\tocrow{Fig. S1}{fig:si_volatility}{Temporal volatility across scales}
\tocrow{Fig. S2}{fig:si_geometry_crosswalk}{Geometry edits and disputed territories}
\tocrow{Fig. S3}{fig:si_regional_crosswalk}{Eurostat and OECD regional code matches}
\tocrow{Fig. S4}{fig:si_method_sensitivity}{Numerical agreement on identical inputs (R9)}
\tocrow{Fig. S5}{fig:si_pw_divergence}{Sensitivity of indicators to population weighting (R1)}
\tocrow{Fig. S6}{fig:si_country_exposure}{Country profiles of area and population weighting}
\tocrow{Fig. S7}{fig:si_external_detail}{Population, area, climate and emissions benchmarks (R2--R5)}
\tocrow{Fig. S8}{fig:si_r10}{Cross-source bias, agreement and decadal stability (R10)}
\tocrow{Fig. S9}{fig:si_r11_r13}{Continuity near historical transitions (R11)}
\tocrow{Fig. S10}{fig:si_r14_r16}{Published and regional benchmark audit (R14 and R16)}
\tocrow{Fig. S11}{fig:si_embedding_stability}{Country and regional profiles and embedding stability}
\tocrow{Fig. S12}{fig:si_pipeline_governance}{Upward aggregation and quality checks}
\tocrow{Fig. S13}{fig:si_shocks}{Pre-specified historical shocks and null controls (R12)}
\tocrow{Fig. S14}{fig:signal_spatial}{Spatial autocorrelation and variograms (R13)}
\tocrow{Fig. S15}{fig:si_temperature_scales}{2020 ERA5 temperature across scales}
\end{tabularx}}

\vspace{0.65em}
{\footnotesize
\begin{tabularx}{\linewidth}{@{}l >{\raggedright\arraybackslash}X r@{}}
\tocrow{Refs.}{sec:si_refs}{Supplementary References}
\end{tabularx}}
}

\clearpage

\section{Panel Schema, Flags and Dictionary}\label{sec:si_schema}

\paragraph*{Write contract}
Before writing each partition, Pandera~\cite{bantilan2020} checks the schema in Table~\ref{tab:si_schema} and rejects duplicate 14-column keys. We accumulate in \texttt{float64} and write in \texttt{float32}.

\paragraph*{Missing values and flags}
The \texttt{core} tier can contain upstream modelled fields and individual publisher-imputed observations, but Matrioskale itself leaves gaps unfilled. A missing unit-period is either absent or stored with a null value and a flag that distinguishes, for example, suppression from non-reporting (about 3.1 million null rows). The writer rejects flags outside Table~\ref{tab:si_flags}. Original publisher and NUTS/TL codes remain in \texttt{flag\_raw}.

\paragraph*{Dictionary and advisory transforms}
Each row in \texttt{variables.parquet} describes one \texttt{(variable\_id, freq, stat, level)} slice, recording concept, family, domain, input and output units, aggregation class, weighting, release tier, provenance, uncertainty metadata, \texttt{quality\_score}, and \texttt{coverage\_fraction} (computed excluding the \texttt{\_\_l2\_rest} and \texttt{\_\_l1\_only} pseudo-units). Unit-conversion metadata document the exact \texttt{pint} operation~\cite{pint} (e.g., multiplying by $44.0095/12.011$ to convert carbon to CO$_2$). Hard physical bounds enforce write-time rejection across 38 concepts (129 variables), and soft bounds flag \texttt{implausible} across 16 concepts without altering values. The 2,390 dictionary rows without a concept mapping consist primarily of ERA5 extrema and spatial dispersion statistics.

The recommendations in \texttt{transforms.parquet} are advisory and leave observations unchanged. They comprise 25,556 \texttt{none}, 14,852 \texttt{log1p}, 10,454 \texttt{logit}, 9,873 \texttt{log} and 2,136 \texttt{asinh} entries, with 5,150 flags for unit--value conflicts.

\paragraph*{Release directory layout}
The three panel directories use the same partition keys. Angle brackets denote placeholders. Each source prefix identifies a source family, such as \texttt{faostat}.

{\footnotesize
\begin{verbatim}
panel/
  annual/level=<level>/domain=<domain>/source=<prefix>/part-<00000>.parquet
  monthly/level=<level>/domain=<domain>/source=<prefix>/part-<00000>.parquet
  static/level=<level>/domain=<domain>/source=<prefix>/part-<00000>.parquet
validation/              (annual and source aggregates for benchmarking)
weights/                 (unit_area.parquet and unit_population.parquet)
variables.parquet        (indicator dictionary, units, provenance, quality)
transforms.parquet       (advisory modelling transforms)
units.parquet            (canonical unit registry)
unit_versions.parquet    (contiguous L1 boundary epochs)
lineage.parquet          (curated territorial transitions)
partitions.parquet       (LP partition and group definitions)
lp_memberships.parquet   (dated LP membership rows)
l2_units.parquet         (L2 units incl. 207 country remainders)
existence.parquet        (unit existence spans)
sources.parquet          (Tier-A source catalogue and vintages)
datapackage.json         (Frictionless Data Package descriptor)
croissant.json           (MLCommons Croissant metadata)
ATTRIBUTIONS.md          (human-readable source credits)
attributions.json        (machine-readable source credits)
compare_report.json      (from-raw rebuild verification report)
README.md                (deposit overview and quick-start guide)
MANIFEST.json            (full file inventory and sizes)
SHA256SUMS               (SHA-256 checksums for all archives and files)
\end{verbatim}
}

Parquet metadata record the schema and code versions, source identifier, vintage and SHA-256 hashes of the raw inputs. The file \texttt{l2\_units.parquet} lists all 207 coastal remainders, areas in \texttt{EPSG:6933} and ISO 3166-2 codes where available.

\section{Border Versioning and Historical Partitions}\label{sec:si_borders}

\paragraph*{Contiguous versions and overlapping records}
Across 260 \texttt{L1} country and territory identifiers, Matrioskale defines 271 contiguous \texttt{(unit\_id, unit\_version, valid\_from, valid\_to)} boundary epochs. Because unit versions cannot pause during temporary national divisions, three unified codes overlap their constituent entities by convention: \texttt{DEU} v1 (1850--1990) beside \texttt{DDR} denotes West Germany, whereas \texttt{VNM} v1 (1850--1976, beside \texttt{VDR}/\texttt{RVN}) and \texttt{YEM} v1 (1850--1989, beside \texttt{YAR}/\texttt{YMD}) carry publisher back-casts onto present-day territory. Whenever overlapping component and back-dated series coexist within the same source, variable, and year, roll-ups exclude the redundant rows automatically.

\paragraph*{Annual assignment and lineage verification}
We record transition dates in \texttt{registry/units/lineage.csv} and \texttt{unit\_versions.csv}, and annual assignments use the status of each unit on 1 July. Under this rule, Slovenia and Croatia enter in 1991 (25 June), while Pakistan retains its earlier extent through 1971 (16 December). The same rule gives 1984 and 2019 as the last years of Greenland's EEC and the United Kingdom's EU membership, respectively.

Programmatic cross-checks via checksummed Wikidata SPARQL queries covered 36 of the 39 curated transitions with 35 exact matches, while the Panama Canal Zone transfer (\texttt{PCZ} to \texttt{PAN}) was verified directly against the treaty date. Historical Gleditsch--Ward and Correlates of War codes rely on exact lookup tables without fuzzy matching (explicitly mapping, for example, Wikidata's \texttt{XKS} to \texttt{XKX}). Pre-unit rows are split into \texttt{territory\_before\_unit} (excluded whenever an ancestor already reports the territory) and \texttt{separate\_before\_unit} (retained as additive when the ancestor is absent). Omitting this distinction would distort the 1990 WDI world population by $-6.7\%$ instead of $-0.4\%$ and inflate Maddison's 1950 world population by 207 million.

\paragraph*{Overlap in the final year of a dissolving state}
When a publisher reports both a dissolving state and its successors in the same transition year---such as \texttt{YUG} alongside \texttt{SVN} and \texttt{HRV} in 1991---the build quarantines the predecessor's final row under \texttt{version\_overlaps\_successor} (logged in the quarantine file rather than the 35-token panel flag vocabulary). Conversely, mergers and series whose historical borders already exclude a departed territory (including \texttt{DDR}/\texttt{DEU}, \texttt{YAR}/\texttt{YMD}/\texttt{YEM}, and \texttt{ANT}/\texttt{ABW}) are retained without quarantine.

\paragraph*{Historical members in undated partitions}
Eleven historical state codes (\texttt{SUN}, \texttt{CSK}, \texttt{YUG}, \texttt{DDR}, \texttt{SCG}, \texttt{ANT}, \texttt{PCZ}, \texttt{YAR}, \texttt{YMD}, \texttt{VDR}, and \texttt{RVN}) are assigned within undated geographical and IAM partitions through 561 audited rules in \texttt{historical\_members.csv} (Table~\ref{tab:si_partitions}): 438 map wholly inside one group, 41 remain unplaced, and 82 assign multi-group dissolutions to the most populous successor at dissolution while tagging both receiving and sibling groups \texttt{historical\_member\_spans\_groups}. Dated EU and World Bank income partitions and current-composition LDC/LLDC/SIDS groupings follow their own membership tables. Where every terminal successor reports back-dated \texttt{separate\_before\_unit} rows, the historical state drops out of the roll-up; conversely, overlap guards suppress back-dated successor rows whenever including them would double-count an active historical state.

\section{Geometry and Numerical Checks}\label{sec:si_geometry}

\paragraph*{Geometry edits and coastal buffers}
Starting from geoBoundaries CGAZ v6.0.0, 73 audited operations in \texttt{registry/geometry/edits.yaml} apply territorial additions and reassignments aligned with UN General Assembly or Security Council resolutions and UN M49 conventions---for example assigning Crimea to \texttt{UKR} (UNGA 68/262), Gaza and the West Bank to \texttt{PSE}, and Western Sahara to \texttt{ESH}, and separating French overseas departments from \texttt{FRA}. Any induced overlap above $1\,\text{km}^2$ is clipped and logged. Before clipping to \texttt{L1}, every \texttt{L2} polygon is repaired via \texttt{make\_valid(method="structure")}. Geodesic 50 km and 12 nm buffers are computed from the exterior coastline after 100 m Douglas--Peucker simplification, whereas land polygons remain unsimplified.

\paragraph*{Regional code matching}
Multiple vintages and coding systems explain why 1,346 exact Eurostat NUTS and OECD TL matches identify only 933 subdivisions (Fig.~\ref{fig:si_regional_crosswalk}). Because many codes map to the same subdivision, users should verify the 2,560 finer \texttt{many\_to\_one} codes before aggregation. Four further codes await manual review and 1,898 remain unmatched, and ten of 61 jurisdictions have neither exact nor nested matches.

\paragraph*{Geometry diagnostics}
All gating geometry checks passed (Table~\ref{tab:si_gates}), whereas three diagnostics identify cases that require care:

\begin{enumerate}
\item \texttt{l2\_within\_l1}: raw CGAZ ADM1 boundaries overhang ADM0 coastlines by more than $\min(1\,\text{km}^2,10^{-3}\times\text{L1 area})$ in 169 countries (reaching 14,020 km$^2$ in Sudan); aggregation operates strictly on \texttt{l2\_clipped} and \texttt{\_\_l2\_rest}.
\item \texttt{l1\_coverage}: 243 of 249 current non-Antarctic statistical units hold distinct land polygons (five share a parent geometry and one has no open boundary source); including Antarctica yields 244 polygons.
\item \texttt{area\_benchmark}: across 215 units compared with WDI land area, differences exceed 5\% in 47 units and 10\% in 22, driven mainly by inland-water conventions and Greenland's ice sheet; total non-Antarctic polygon area exceeds WDI by 3.6\%, and total land area including Antarctica is $146.82\times10^6$ km$^2$.
\end{enumerate}

\paragraph*{GEOS 3.14.1 audit and arithmetic}
After identifying a GEOS 3.14.1 numerical defect in \texttt{difference(poly, union\_all(parts))} that affected seven RESOLVE ecoregion slivers, we audited every geometry operation and recomputed \texttt{\_\_l2\_rest} iteratively across all 207 subdivided countries, confirming a 0.0 km$^2$ symmetric difference and zero impact on panel boundaries.

Analytic authalic cell areas agree with exact country areas to $10^{-9}$, whereas uniform-area approximations deviate by $>10^{-5}$ in 81 of 243 units and authalic versus \texttt{EPSG:6933} differences stay within $1.1\times10^{-6}$. Per-cell \texttt{L2}--\texttt{L1} tiling passes within $10^{-6}$ relative or $5\times10^{-5}$ km$^2$ absolute error. We accumulate second moments for \texttt{std\_aw} in \texttt{float64} around a constant per-field shift, which avoids cancellation while preserving additivity. Population matrices satisfy $|\sum_j P_{ij}-\text{pop}_i|\le10^{-6}\times\max(\text{pop}_i,1)$, and two independent blind classifications of all 757 WorldTensor fields agreed 100\% on extensive versus intensive treatment.

\paragraph*{Valid coverage}
At \texttt{L1}, \texttt{L2}, and coastal levels, statistics require at least 50\% valid area (and 50\% valid population for \texttt{mean\_pw}), evaluated against $0.5-10^{-12}$ with withheld rows logged in the coverage sidecar. Rows with applicable valid share in $[50\%,90\%)$ are retained with \texttt{aggregated\_partial} alongside \texttt{valid\_frac}, whereas \texttt{L0} and \texttt{LP} roll-ups enforce a 90\% threshold.

\section{Tabular Aggregation and Indicator Selection}\label{sec:si_rollup}

\paragraph*{Roll-up rules}
The file \texttt{rollup\_rules.csv} assigns each tabular \texttt{(variable\_id, freq)} pair with country observations one rule. Of 18,397 pairs, 9,151 use \texttt{sum}, 1,528 use \texttt{weighted\_mean} and 7,718 use \texttt{none} (including 1,875 unreviewed defaults).

\begin{itemize}
\item Indices, composite scores, categorical codes, \texttt{count\_distinct}, and uncertainty bounds always use \texttt{none}.
\item Rates require a denominator-matched weight from the same source and year (e.g., births, cropland, GDP, labour force, or multidimensional poverty headcount); total population is used only when it is the true denominator.
\item Real GDP-component growth rates follow World Bank GDP-weighting conventions, whereas per-capita, non-GDP, contribution, and nominal local-currency growth rates (e.g., FAOSTAT 61550) use \texttt{none}.
\item Subgroup rates (such as cohort survival, mean years of schooling, age-specific fertility, or subgroup labour participation) default to \texttt{none} whenever the exact subgroup denominator is absent.
\end{itemize}

\paragraph*{Weights and coverage}
Weight lookup resolves hierarchically: first from the same source, then from the same publisher, and finally from the panel reference population (World Bank total population, since UN WPP is Tier C). Coverage gates apply GHS-POP or land area uniformly within each basis, and historical states inherit the sum of their successors' populations. Across 301.7 million candidate group-years, 198.1 million (65.7\%) clear the 90\% threshold and 103.6 million are withheld, with pass rates varying across IAM (66.7\%), political (60.4\%), UN geoscheme (45.6\%), income (35.0\%), special-status (21.9\%), and \texttt{L0} (21.4\%) groupings.

\paragraph*{Selecting the starting set}
To give users a starting point, the deterministic greedy selector screens 18,397 tabular variable--frequency pairs over 1960--2025 across 17 \texttt{un\_subregion} groups using $a_{\min}=0.05$, $t_{\min}=10$ yr, $\rho=0.25$, $k_{\min}=10$, $k_{\max}=100$ per family, $\lambda=0.5$, $\varepsilon=0.05$, and $g_{\min}=0.01$. Of 10,763 qualifying candidates, the selector picks 1,355 indicators (spanning 877 family--concept pairs and 808 concepts); adding 35 native \texttt{L0} series completes the 1,390-indicator entry set.

\section{Rebuild and ERA5 Verification}\label{sec:si_hpc}

\paragraph*{Stream-specific treatment}
Among 757 active $0.25^\circ$ WorldTensor fields, 15 lack a valid polygon aggregation (summed pressures or depths, averaged categorical codes, and local Gini indices), seven fail upstream quality checks, 11 factor-scaled extensive layers enter \texttt{extended}, 326 fields superseded by native sources sit in \texttt{validation\_only}, and 398 enter \texttt{core}. For \texttt{wt\_gdp\_\allowbreak per\_capita}, cell values reproduce Kummu et al.\ v3 (2017 international dollars, doi:10.5281/zenodo.16741980), whereas WorldTensor's upstream metadata carries a constant-2021 label; the v1.0 release dictionary and the pipeline registry record the verified 2017 international-dollar basis and keep the upstream label as provenance (\texttt{unit\_raw}).

Of 68 ERA5 variables (1940--2025), 65 come from Destination Earth's Earth Data Hub (13-bit mantissa, within $2^{-14}$ of CDS) and three from Copernicus CDS (\texttt{cbh}, \texttt{deg0l}, \texttt{lsp}). For accumulations, we multiply each monthly mean daily amount by the number of days in the month before summing. Annual statistics require all 12 months. We exclude categorical \texttt{ptype} and retain monthly polygon aggregates only as intermediates.

Coarse-grid parsers mask constant sentinel bands in the NOAAGlobalTemp Ross Sea and along the southern margin of CEDA SPEI. RESOLVE polygon overlaps exceeding $10^{-6}$ of unit area attach \texttt{low\_reliability} in \texttt{KEN} and \texttt{MYS} and their regions. Native point catalogues (UCDP GED, IBTrACS, and Global Energy Monitor) are not ingested in v1.0 because their variable mappings are not yet reviewed; their WorldTensor gridded counterparts remain in \texttt{validation\_only}.

\paragraph*{Source versions}
The NOAA temperature grid and global series use NOAAGlobalTemp 6.1 (doi:10.25921/vvaa-wq11). Precipitation uses monthly GPCP v2.3. The drought series use CHIRPS--GLEAM SPEI at 3, 6 and 12 months. NOAA GML assigns separate identifiers to CO$_2$ (doi:10.15138/9N0H-ZH07) and to CH$_4$, N$_2$O and SF$_6$ (doi:10.15138/P8XG-AA10). For radiative forcing and aerosols we use IGCC 2024 (doi:10.5281/zenodo.15639576) and GloSSAC v2.22 (doi:10.5067/GLOSSAC-L3-V2.22). The PIP release is \texttt{20260324\_2021\_01\_02\_PROD} and the BACI vintage is V202601.

\paragraph*{Rebuild order}
Running \texttt{scripts/hpc/rebuild.sh} into an isolated CMCC cluster build root executes eight dependency-ordered batch stages: (1) geometry and weights, (2) coverage matrices, (3) ecoregions and existence spans, (4) gridded and point aggregates, (5) tabular parses, (6) coarse-grid and road aggregates, (7) ERA5 and SPEI aggregation from stored accumulators and rasters, and (8) panel assembly, roll-ups, coverage logging, cross-scale/quality/uncertainty checks, and greedy entry selection.

\paragraph*{Reproducing the figures}
From the pinned environment, run the following command with the two directory paths substituted.
{\footnotesize
\begin{verbatim}
matrioskale figures paper-v2 --inputs ROOT --out OUTPUT
\end{verbatim}
}
\texttt{ROOT} contains the release build, deposit metadata and regional crosswalk. The build supplies panel extracts, geometry, unit records, intersection matrices, the 2020 ERA5 temperature grid and validation results. The function \path{matrioskale.figures.paper_v2.inputs.stage_inputs} can stage these inputs from a full build. The original PDF and PNG panels used in the layouts ship with the code in \path{paper/legacy_art} and are read by default, and \texttt{--art} selects another directory. Note that the nine deposit archives alone omit some of these inputs. The command writes 24 figure PDFs to \texttt{OUTPUT}.

\paragraph*{Equivalence criteria and ERA5 verification}
Rebuild verification requires exact primary-key, row-count, and schema parity plus numerical agreement within $10^{-6}$ relative (with absolute tolerances of $10^{-2}$ for \texttt{std\_*}, $10^{-8}$ for near-zero values, and $10^{-6}$ for benchmark residuals; RESOLVE sliver differences remained $\le 2.5\times10^{-9}$ km$^2$).

Because cached sparse matrices differ slightly across CPU architectures, ERA5 matrices are verified numerically against a $10^{-5}$ gate, achieving maximum differences of $1.4\times10^{-12}$ (\texttt{L1}), $4.4\times10^{-11}$ (\texttt{L2}), $1.5\times10^{-12}$ (50 km coast), and $8.8\times10^{-14}$ (12 nm coast). Independently re-downloading 21 of the 68 ERA5 variables over 86 years (1,806 variable-years, 1,806 monthly files, and 7,224 annual intermediates) matched within tolerance with timestamp-only sidecar differences, and 272 WorldTensor climate accumulators reproduced within $1.5\times10^{-14}$. All 589 files tracked in \texttt{compare\_report.json} achieved exact key, row-count, and schema parity: 571 matched identically in content (419 byte-identical), 11 trade and cross-scale files (BACI and ITPDE) agreed within $1.2\times10^{-7}$ relative, and seven reflected documented pre-release corrections to Global Carbon Budget attribution (nine variables), quality/selection columns across three cross-scale companion dictionaries, skipped-variable ordering, and recorded file sizes. The rebuilt artefacts constitute the v1.0 release and can be reproduced from the pinned publisher inputs or checksummed raw mirror.

\section{Source Licensing and Pipeline Audit}\label{sec:si_audit}

\paragraph*{Pre-release audits}
Table~\ref{tab:si_audit} reports the licence review, mutation tests and safety audit. Following the mutation tests, we added regression tests for all 41 undetected mutations and checked eight data families against published figures, including ComCat $M\ge6$ counts and PIP's 2022 Gini for India (25.51 versus 25.5). The 17 fixes addressed atomic writes, publication locks, Tier-A enforcement, ERA5 provenance and statistic-specific bounds.

\paragraph*{Changes from the audits}
In response to the audits we switched to geodesic coastal buffers, checked matrix invariants during aggregation, tagged gridded roll-ups \texttt{present\_day\_boundary} and removed heuristic country matching. All adapters now enforce vintages and hard bounds and quarantine scale errors, including $1{,}000\times$ World Bank GEM discrepancies. Parsers retain CC BY non-CO$_2$ gases from JRC EDGAR NUTS2 and remove restricted rows from WDI (SIPRI), FAOSTAT, IMF Fiscal Monitor, Gapminder (post-1950 UN WPP) and FAO (UNFCCC-derived emissions).

\paragraph*{Licences for weights, boundaries and reference inputs}
Table~\ref{tab:si_sources} lists panel sources. The following terms apply to auxiliary inputs.

\begin{itemize}
\item \textbf{Tier A:} GHS-POP R2023A population weights (CC BY 4.0 under the European Commission), Natural Earth geometry fills (CC0 1.0), Wikidata lineage checks (CC0 1.0), and IAMC common-definitions partitions (CC0 1.0).
\item \textbf{Tier B (excluded from deposit):} geoBoundaries CGAZ geometry carries per-country ODbL or CC BY-SA terms; the open geometry recipe attributes geoBoundaries CGAZ 2023-09-14, Runfola et al.\ 2020, OpenStreetMap contributors (ODbL 1.0), and individual national sources.
\item \textbf{Reference authorities (factual use only):} Gleditsch--Ward (no explicit licence statement, unclassified) and Correlates of War (citation requested, no redistribution grant; Tier C) provide historical state existence dates, while UN M49 (Tier C) provides statistical codes and grouping facts without redistributing the UN reference table.
\end{itemize}

Drought indicators come exclusively from the CEDA Global High-Resolution Drought Indices (\texttt{ceda\_global\_\allowbreak drought\_indices}, OGL-UK-3.0), while the CSIC SPEI Global Drought Monitor (ODbL 1.0, Tier B) is blocked. WorldTensor is licensed CC BY 4.0 and excludes CC BY-NC-ND 4.0 EDGAR fossil CO$_2$ layers upstream; we relied on WorldTensor's registry for its remaining upstream layers without re-auditing them individually.

\clearpage

\section*{Supplementary Tables}
\markboth{Supplementary Tables}{}

\begin{table}[!htbp]
\centering
\caption{\textbf{Canonical 17-column panel schema (14 primary-key + 3 value/provenance columns).} Enforced by Pandera prior to Parquet serialization; \texttt{level} is stored as a Hive directory partition key (16 columns per file).}\label{tab:si_schema}
\footnotesize
\begin{tabularx}{\linewidth}{@{}l l >{\raggedright\arraybackslash}X@{}}
\toprule
Column & Arrow / Polars type & Role and allowed values \\
\midrule
\rowcolor{tint}\multicolumn{3}{@{}l}{\textit{Primary-key columns (14)}} \\
\texttt{level} & dict(string) & Hive partition key: \texttt{l0}, \texttt{lp}, \texttt{l1}, \texttt{l2}, \texttt{coastal\_50km}, \texttt{coastal\_12nm}, \texttt{disputed} \\
\texttt{unit\_id} & dict(string) & ISO3, ADM1, partition group ID, \texttt{WLD}, or pseudo-unit (\texttt{\_\_l2\_rest}, \texttt{\_\_l1\_only}) \\
\texttt{unit\_version} & int16 & Contiguous boundary-epoch version integer $\ge 1$ \\
\texttt{freq} & dict(string) & \texttt{A} (annual), \texttt{M} (monthly), \texttt{S} (static) \\
\texttt{year} & int16 (nullable) & Calendar year (\texttt{YYYY}); null iff \texttt{freq = S} \\
\texttt{month} & int8 (nullable) & Calendar month ($1$--$12$); null unless \texttt{freq = M} \\
\texttt{variable\_id} & dict(string) & Stable canonical variable identifier \\
\texttt{sex} & dict(string) & Demographic qualifier: \texttt{total}, \texttt{female}, \texttt{male} (or null) \\
\texttt{age\_band} & dict(string) & Age-band token (\texttt{total}, \texttt{<lo>\_<hi>}, \texttt{<lo>\_plus}, or null) \\
\texttt{education\_level} & dict(string) & Education token (\texttt{total}, \texttt{no\_schooling}, \texttt{isced0}--\texttt{isced8}, or null) \\
\texttt{stat} & dict(string) & \texttt{value}, \texttt{sum}, \texttt{mean\_aw}, \texttt{mean\_pw}, \texttt{std\_aw}, \texttt{min}, \texttt{max}, \texttt{total}, \texttt{valid\_frac}, \texttt{class\_area\_km2}, \texttt{count\_distinct} \\
\texttt{scenario} & dict(string) & \texttt{historical} in v1.0 \\
\texttt{model} & dict(string) & Source/reanalysis model identifier (or null) \\
\texttt{vintage} & dict(string) & Pinned source release vintage \\
\midrule
\rowcolor{tint}\multicolumn{3}{@{}l}{\textit{Value and provenance columns (3)}} \\
\texttt{value} & float32 (nullable) & Harmonised numeric value (null iff a missingness token is set in \texttt{flag}) \\
\texttt{flag} & string (nullable) & \texttt{NULL} or semicolon-joined sorted tokens from the closed vocabulary (Table~\ref{tab:si_flags}) \\
\texttt{flag\_raw} & string (nullable) & Verbatim upstream publisher flag or NUTS/TL source regional code \\
\bottomrule
\end{tabularx}
\end{table}

\FloatBarrier
\begin{table}[!htbp]
\centering
\caption{\textbf{Closed 35-token panel flag vocabulary in \texttt{flag}.} Cells carry \texttt{NULL} (unflagged) or semicolon-joined unique tokens sorted A--Z; unlisted tokens fail the write contract.}\label{tab:si_flags}
\footnotesize
\begin{tabularx}{\linewidth}{@{}>{\raggedright\arraybackslash}p{5.0cm} >{\raggedright\arraybackslash}X@{}}
\toprule
Flag token(s) & Meaning \\
\midrule
\rowcolor{tint}\multicolumn{2}{@{}l}{\textit{Missingness (4 tokens; sole tokens allowed when \texttt{value = NULL})}} \\
\texttt{value\_missing}, \texttt{missing\_not\_reported} & Explicit missing observation; source did not report a value \\
\texttt{missing\_suppressed}, \texttt{not\_applicable} & Value suppressed for confidentiality/quality, or structurally inapplicable \\
\midrule
\rowcolor{tint}\multicolumn{2}{@{}l}{\textit{Source provenance and temporal scope (10 tokens)}} \\
\texttt{observed\_provisional}, \texttt{source\_estimate} & Publisher marks value as provisional or official estimate \\
\texttt{source\_imputed}, \texttt{source\_interpolated}, \texttt{source\_forecast} & Publisher imputation, interpolation or forecast. Check row flags in both \texttt{core} and \texttt{extended}. \\
\texttt{series\_break}, \texttt{censored\_upper\_bound} & Documented methodology break; observation censored at reported upper threshold \\
\texttt{period\_span}, \texttt{start\_year\_unknown} & Multi-year period average/span; exact start year of span unspecified upstream \\
\texttt{third\_party\_source} & Third-party observation verified CC BY-compatible (e.g., audited FAOSTAT flag X) \\
\midrule
\rowcolor{tint}\multicolumn{2}{@{}l}{\textit{Weighting and aggregation (9 tokens)}} \\
\texttt{weight\_interpolated}, \texttt{weight\_projected} & Population weight interpolated between 5-year GHS-POP epochs, or (years $\ge 2021$) derived from the projected 2025/2030 epochs \\
\texttt{extrapolated\_nearest\_\allowbreak epoch\_pre}, \texttt{...\_post} & Population weight clamped to earliest or latest available GHS-POP epoch \\
\texttt{aggregated\_partial}, \texttt{value\_partial} & Gridded valid-area or valid-population share in $[50\%, 90\%)$ (\texttt{valid\_frac} kept); partial tabular coverage \\
\texttt{missing\_members}, \texttt{no\_observed\_members} & \texttt{LP}/\texttt{L0} roll-up passed 90\% gate but lacked $\ge 1$ member; all members imputed/interpolated/forecast \\
\texttt{allocation\_exceeds\_area} & Extensive \texttt{sum} row whose coastal allocated area exceeds $10\times$ polygon area \\
\midrule
\rowcolor{tint}\multicolumn{2}{@{}l}{\textit{Boundary and lineage (6 tokens)}} \\
\texttt{present\_day\_boundary} & Value computed on or back-cast to present-day unit geometry \\
\texttt{separate\_before\_unit}, \texttt{territory\_before\_unit} & Pre-unit row without overlapping ancestor (additive) vs.\ with reported ancestor (excluded from sums) \\
\texttt{historical\_member\_\allowbreak spans\_groups} & \texttt{LP} group-year includes or borders a historical state placed by largest-successor rule \\
\texttt{l1\_only\_precision}, \texttt{l2\_rest} & Observation resolved only to \texttt{L1} (\texttt{\_\_l1\_only}) or residual \texttt{L2} remainder (\texttt{\_\_l2\_rest}) \\
\midrule
\rowcolor{tint}\multicolumn{2}{@{}l}{\textit{Geometry and quality screening (6 tokens)}} \\
\texttt{coast\_snapped}, \texttt{empty\_geometry} & Sea point within 12\,nm snapped geodesically to nearest \texttt{L1} land; unit lacks polygon geometry \\
\texttt{country\_code\_mismatch}, \texttt{low\_reliability} & Raw point/source code disagreed with spatial polygon; upstream polygon overlap $>10^{-6}$ (RESOLVE) \\
\texttt{implausible}, \texttt{temporal\_outlier} & Outside soft concept bound or flagged temporal jump (retained unmodified; never applied to gaps) \\
\bottomrule
\end{tabularx}
\end{table}

\FloatBarrier
\begin{table}[!htbp]
\centering
\caption{\textbf{Summary of the 56 defined \texttt{LP} partitions.} 54 partitions are populated across 973 groups and 12,844 dated membership rows.}\label{tab:si_partitions}
\footnotesize
\begin{tabularx}{\linewidth}{@{}>{\raggedright\arraybackslash}p{3.9cm} >{\raggedright\arraybackslash}p{3.1cm} >{\raggedright\arraybackslash}p{2.6cm} >{\raggedright\arraybackslash}X@{}}
\toprule
Partition family & Authority & Roll-up mode & Coverage and notes \\
\midrule
IAM native regions (R5, R10, WITCH, REMIND, MESSAGE, IMAGE, GCAM, AIM, COFFEE) & IAMC common-definitions (CC0)~\cite{iamc2026} & Present-day (undated) & Dominates \texttt{LP} coverage (96.0\% of \texttt{LP} coverage rows); 2 AIM sets non-country-unions, empty by design \\
UN geoscheme (regions, subregions) & UNSD M49~\cite{unsd_m49} (membership facts released; table not redistributed) & Present-day (undated) & Exhaustive over M49 units; \texttt{WLD} = sum of UN regions + \texttt{disputed} + \texttt{XKX} \\
World Bank income groups & World Bank~\cite{worldbank_wdi} & Dated (annual) & Historical annual classifications; no historical dissolved states \\
European Union (EEC/EU) & EU treaties & Dated (1958--2025) & Tracks accessions and exits (\texttt{GRL} 1984, \texttt{GBR} 2019) via 1 July rule \\
LDC, LLDC, SIDS & UN-OHRLLS (facts) & Current composition & Present-day status applied across all years (no historical graduation table) \\
\bottomrule
\end{tabularx}
\end{table}

\begin{table}[!htbp]
\centering
\caption{\textbf{Gating invariants, numerical tolerances, and canonical v1.0 pass status.} Failure of any gate halts the build.}\label{tab:si_gates}
\footnotesize
\begin{tabularx}{\linewidth}{@{}>{\raggedright\arraybackslash}p{3.8cm} >{\raggedright\arraybackslash}X l@{}}
\toprule
Gate & Invariant and tolerance & Result \\
\midrule
Gridded mass conservation & $|\Sigma\text{L1}+\text{disputed}+\text{\_ocean}-\text{grid}|/|\text{grid}| \le 10^{-9}$ & Pass ($1.2\times 10^{-16}$) \\
Allocation matrix $F$ & Column sums equal $1 \pm 10^{-12}$ & Pass \\
\texttt{L2}--\texttt{L1} tiling identity & Clipped \texttt{L2} + \texttt{\_\_l2\_rest} equals \texttt{L1} in WGS84 & Pass (max $1.39\times 10^{-13}$) \\
Per-cell \texttt{L2}--\texttt{L1} coverage & Miss $\le 10^{-6}$ rel.\ or $\le 5\times 10^{-5}\,\text{km}^2$ abs. & Pass \\
Population matrix row sum & $|\sum_j P_{ij}-\text{pop}_i| \le 10^{-6}\times\max(\text{pop}_i, 1)$ & Pass \\
Population unassigned share & Global \texttt{\_unassigned} residual $< 1\%$ across 12 epochs & Pass (0.69\%--0.75\%) \\
Tabular \texttt{WLD} sum identity & Released \texttt{WLD} vs.\ independent \texttt{L1} sum $\le 10^{-6}$ rel. & Pass (90,410 rows, 0 fail) \\
Write contract \& hard bounds & Pandera schema, key uniqueness, Tier-A gate, 129 hard-bounded vars & Pass (0 violations) \\
Automated test suite & Regression, contract, and mutation tests (2,328 on the cluster; 6 HPC-script tests run locally) & Pass (2,334 passed, 0 fail) \\
\bottomrule
\end{tabularx}
\end{table}

\FloatBarrier
\clearpage
{\footnotesize
\begin{xltabular}{\linewidth}{@{}l >{\raggedright\arraybackslash}p{3.5cm} >{\raggedright\arraybackslash}X@{}}
\caption{\textbf{Complete R1--R16 validation studies and native cross-scale reconciliation metrics.}}\label{tab:si_validation_full}\\
\toprule
Study & Domain / Question & Detailed canonical result \\
\midrule
\endfirsthead
\caption[]{\textbf{Complete R1--R16 validation studies and native cross-scale reconciliation metrics (continued).}}\\
\toprule
Study & Domain / Question & Detailed canonical result \\
\midrule
\endhead
\bottomrule
\endlastfoot
R1 & Area vs.\ population weighting & 179 core and 240 validation-only fields: median of per-variable median $|z| = 0.339$; 15 variables $> 1.0$. \\
R2 & Population vs.\ WDI & 189 \texttt{L1} units (2020, 3-way): GHS-POP median $|\text{rel}| = 2.0\%$; WorldTensor GPW $= 11.3\%$. \\
R3 & Land area vs.\ WDI & 215 \texttt{L1} units: median $|\text{rel}| = 1.9\%$; worst outlier \texttt{GRL} ($5.25\times$, ice sheet excluded by WDI). \\
R4 & \href{https://catalogue.ceda.ac.uk/uuid/9cf07e92afaa405da4f40b6733f362d3/}{CRU TS 4.09} vs.\ ERA5 & 242 \texttt{L1} units (1950--2024), CRU minus WorldTensor ERA5. Temperature bias $+0.263\,^\circ\text{C}$, median $r = 0.91$; precipitation bias $-0.49\%$, median $r = 0.66$ (weakest on small Caribbean islands). \\
R5 & Fossil CO$_2$ vs.\ GCB 2025 & 212 \texttt{L1} units (2020): GCB world exact $+0.0\text{ Mt}$ sum-of-parts ($34{,}320 + 581 + 259 \approx 35{,}160\text{ Mt}$ with rounded components; CO$_2$:C $= 44.0095/12.011$); WorldTensor ODIAC2024 land (doi:10.17595/20170411.001) vs.\ GCB $= 45.4\%$ overall ($28.7\%$ for $\ge 1\text{ MtC}$). \\
R6 & Coverage method sensitivity & Exact $= 146.82\times 10^6\,\text{km}^2$ (0\%); centre-in-polygon $= 1.7\%$ median error, 33 units dropped; all-touched $= 44\%$ median error. \\
R7 & Grid resolution sensitivity & GHS-POP area-share median $|\text{rel}|$: $0.28\%$ ($0.25^\circ$) to $1.5\%$ ($1.0^\circ$). \\
R8 & Gridded \texttt{L2}$\rightarrow$\texttt{L1} closure & \texttt{mean\_aw} (395 vars, 4.62M rows): median max rel.\ $1.6\times 10^{-8}$, worst $3.6\times 10^{-5}$; \texttt{sum} (14 vars, 51k rows): median $4.7\times 10^{-8}$, worst $1.0\times 10^{-7}$; 389/409 (95.1\%) $\le 10^{-6}$. \\
R9 & Secondary \texttt{EPSG:6933} parity & 10 vars (2020): max rel.\ difference $3.86\times 10^{-8}$ (GHSL built volume; $1.52\times 10^{-8}$ population; $3.86\times 10^{-11}$ 2\,m temp.); 0 rows $> 10^{-6}$. \\
R10 & Cross-source agreement & 118 pairs in 8 concepts (117 log-ratio + 1 temperature; ERA5 vs.\ WorldTensor bias $3.3\times 10^{-5}\,\text{K}$, limits width $0.0044\,\text{K}$ over 243 units); IDB vs.\ WDI within 5\% on 82.7\% (life expectancy, $n=8{,}431$) and 73.2\% (population, $n=14{,}190$) of unit-years. \\
R11 & Boundary continuity & 53 eligible slow-stock comparisons across 16 transitions before deduplication. No headline jumps among 8 predecessor comparisons and 6 among 42 back-cast comparisons, across 4 transitions (\texttt{PAK} 1972, \texttt{VNM} 1977, \texttt{YEM} 1990, \texttt{DEU} 1991). \\
R12 & Pre-specified shocks & 12/15 pass, 0 fail, 3 no data (two are land-only \texttt{L0} vs.\ ocean-inclusive GMST); null control 6/44 false positives (13.6\%). \\
R13 & Spatial autocorrelation & 98 tests for 79 indicators in 2015 (57 country, 41 regional). At nominal $p\le0.05$, 89 met the threshold versus 5 after shuffling. Median observed $I=0.55$ and median shuffled $|I|=0.016$. \\
R14 & Published benchmarks & 22 nominated benchmarks, 20 evaluated, with 19 passes and 1 failure (OWID 2019 oil CO$_2$ differs by 10.1\% from its native total, with bunkers excluded from the country sum); 2 independent (both without a matched series), 10 same-source, 10 pipeline-integrity; 0 hard-bound and 104 soft-bound violations. \\
R15 & Uncertainty census & 77 core variables (0.44\%; 79 variable-levels) carry publisher uncertainty (combinations by domain include agriculture 24, governance 13, education 40 and inequality 2); 0 independent calibration pairs (Table~\ref{tab:si_r15}). \\
R16 & Subnational DOSE \& Kotz & DOSE: 341/1,660 regions matched (281 code, 60 IoU $\ge 0.9$); OECD TL2 GDP 91.1\% ($n=4{,}934$) and pop 99.4\% ($n=5{,}421$) within 10\%. Kotz \texttt{L2} ERA5: near-1:1 across 291 regions. \\
Xscale & Native source reconciliation & 122,400 \texttt{L2}$\rightarrow$\texttt{L1} rows (12,050 non-closing: 1,805 missing members, 6 native zero, 10,239 unexplained by the cause rules); 3,221 \texttt{L1}$\rightarrow$\texttt{LP} (953 non-closing: 588 missing, 50 gap-filled, 138 weighted mean, 177 unexplained); 36,044 \texttt{L1}$\rightarrow$\texttt{WLD} (18,347 non-closing, all missing members). \\
\end{xltabular}
}

\FloatBarrier
\clearpage
\begin{table}[!htbp]
\centering
\caption{\textbf{Summary of the pre-release 562-source live licence audit and nine-area algorithmic audit.}}\label{tab:si_audit}
\footnotesize
\begin{tabularx}{\linewidth}{@{}>{\raggedright\arraybackslash}X r@{}}
\toprule
Audit track / Verdict & Count \\
\midrule
\rowcolor{tint}\multicolumn{2}{@{}l}{\textit{Live licence re-check (562 non-WorldTensor sources)}} \\
Confirmed as recorded & 409 \\
Unreachable (bot walls / JS-only; blocked from consumption) & 59 \\
No licence record (blocked) & 52 \\
Misread clause (corrected) & 14 \\
Looser than recorded / Confirmed Tier A on escalation & 14 \\
Stricter than recorded / Changed / Lowered to Tier C / Access-gated & 14 \\
\midrule
\rowcolor{tint}\multicolumn{2}{@{}l}{\textit{Algorithmic and pipeline-safety audit (9 core areas)}} \\
Design decisions audited (agreed / disagreed / other) & 254 (186 / 59 / 9) \\
Mutation-testing faults killed on first pass (survivors added as tests) & 72 / 113 (64\%) \\
Code \& data-safety audit probes reproduced and fixed & 17 \\
\bottomrule
\end{tabularx}
\end{table}

\FloatBarrier
{\scriptsize\sloppy
\begin{xltabular}{\linewidth}{@{}>{\raggedright\arraybackslash}p{4.3cm} >{\raggedright\arraybackslash}X >{\raggedright\arraybackslash}p{2.3cm} >{\raggedright\arraybackslash}p{3.0cm}@{}}
\caption{\textbf{Complete catalogue of 80 Tier-A panel sources in Matrioskale v1.0 (69 tabular, 11 gridded/point).} Generated automatically from \texttt{registry/sources/*.yaml} at release freeze.}\label{tab:si_sources} \\
\toprule
Source ID & Publisher / Dataset & Licence (SPDX) & Temporal span \& levels \\
\midrule
\endfirsthead
\caption[]{\textbf{Complete catalogue of 80 Tier-A panel sources in Matrioskale v1.0 (continued).}} \\
\toprule
Source ID & Publisher / Dataset & Licence (SPDX) & Temporal span \& levels \\
\midrule
\endhead
\bottomrule
\endlastfoot
boix\_miller\_rosato\_democracy & Carles Boix, Michael K. Miller, Sebastian Rosato (Harvard Dataverse) / Boix-Miller-Rosato Dichotomous Coding of Democracy, 1800-2020 & CC0-1.0 & 1850--2020; l1 \\
ceda\_global\_drought\_indices & Gebrechorkos et al.\ (Hydro-JULES), CEDA / Global high-resolution drought datasets from 1981--2022 & OGL-UK-3.0 & 1981--2022; disputed, l0, l1, l2, lp \\
census\_bureau\_idb & U.S. Census Bureau / International Database (IDB) & CC0-1.0 & 1950--2025; l0, l1, lp \\
cepii\_baci & CEPII / BACI - International Trade Database at the Product Level & etalab-2.0 & 1995--2024; l0, l1, lp \\
ecmwf\_era5\_monthly & ECMWF / Copernicus Climate Change Service (C3S) / ERA5 monthly averaged data on single levels from 1940 to present & CC-BY-4.0 & 1940--2025; disputed, l0, l1, l2, lp \\
edh\_era5\_single\_levels\_monthly & ECMWF / C3S (producer); B-Open (processor); DestinE Platform / Earth Data Hub (host) / ERA5 monthly data on single levels -- atmosphere (Earth Data Hub Zarr mirror of CDS ERA5 monthly means) & CC-BY-4.0 & 1940--2025; disputed, l0, l1, l2, lp \\
eurostat\_business\_demography & Eurostat / European Commission / Eurostat Business demography by NUTS 3 region (bd\_hgnace\_r, bd\_size\_r) & CC-BY-4.0 & 2013--2023; l1, l2, lp \\
eurostat\_degurba & Eurostat (European Commission) / Eurostat Degree of Urbanisation (DEGURBA) & CC-BY-4.0 & 1992--2025; l1, lp \\
eurostat\_demography & Eurostat (European Commission) / Eurostat population and demography statistics & CC-BY-4.0 & 1960--2026; l1, l2, lp \\
eurostat\_eusilc & Eurostat / EU Statistics on Income and Living Conditions (EU-SILC) & CC-BY-4.0 & 1995--2025; l1, l2, lp \\
eurostat\_lfs & Eurostat / EU Labour Force Survey (LFS) & CC-BY-4.0 & 1983--2025; l1, l2, lp \\
eurostat\_migration & Eurostat (European Commission) / Eurostat migration and asylum statistics & CC-BY-4.0 & 1998--2025; l1, lp \\
eurostat\_nama & Eurostat / European Commission / Eurostat National Accounts (main GDP and income aggregates) & CC-BY-4.0 & 1975--2025; l1, lp \\
eurostat\_nrg\_bal & Eurostat / European Commission / Eurostat Complete Energy Balances (nrg\_bal\_c) & CC-BY-4.0 & 1990--2024; l1, lp \\
eurostat\_regional\_accounts & Eurostat / European Commission / Eurostat Regional Economic Accounts (NUTS2/NUTS3 GDP and GVA) & CC-BY-4.0 & 2000--2024; l1, l2, lp \\
eurostat\_tourism & Eurostat (European Commission) / Eurostat tourism statistics (arrivals, nights spent) & CC-BY-4.0 & 1990--2025; l1, l2, lp \\
eurostat\_tran\_r\_elvehst & Eurostat / European Commission / Eurostat Stock of electric vehicles by category and NUTS 2 region (tran\_r\_elvehst) & CC-BY-4.0 & 2005--2024; l1, l2, lp \\
fao\_agri\_energy\_ghg\_emissions & Flammini et al.\ (FAO), ESSD / Emissions of greenhouse gases from energy use in agriculture, forestry and fisheries: 1970--2019 & CC-BY-4.0 & 1970--2019; l1, lp \\
fao\_faostat & Food and Agriculture Organization of the United Nations (FAO) / FAOSTAT & CC-BY-4.0 & 1961--2026; l0, l1, lp \\
fao\_faostat\_emissions & Food and Agriculture Organization of the United Nations / FAOSTAT Emissions Totals (Agrifood Systems) & CC-BY-4.0 & 1961--2025; l0, l1, lp \\
fao\_forest\_carbon\_emissions\_removals & FAO (Tubiello et al., via ESSD data descriptor) / Carbon emissions and removals from forests, new estimates 1990-2020 & CC-BY-4.0 & 1990--2019; l1, lp \\
fao\_fra & FAO — Food and Agriculture Organization of the United Nations / Global Forest Resources Assessment (FRA) & CC-BY-4.0 & 1990--2025; l0, l1, lp \\
fao\_woodfuel\_ghg\_emissions & FAO (Flammini et al., via ESSD data descriptor) / Quantifying greenhouse gas emissions from wood fuel use by households & CC-BY-4.0 & 1990--2019; l1, lp \\
forster\_igcc\_erf & Smith, Walsh, Gillett et al.\ (IGCC), Zenodo / Indicators of Global Climate Change 2024 (effective radiative forcing, Forster et al.) & CC-BY-4.0 & 1750--2024; l0 \\
gcp\_carbon\_budget\_fossil & Global Carbon Project / National Fossil Carbon Emissions 2025 (Global Carbon Budget 2025, workbook v0.3) & CC-BY-4.0 & 1850--2024; l0, l1, lp \\
ggdc\_maddison & Groningen Growth and Development Centre, University of Groningen / Maddison Project Database (2023 release) & CC-BY-4.0 & 1--2022; l0, l1, lp \\
ilo\_ilostat & International Labour Organization (ILO) / ILOSTAT & CC-BY-4.0 & 1946--2025; l1, lp \\
ilo\_modelled\_estimates & International Labour Organization (ILO) / ILO Modelled Estimates and Projections (labour force, employment, unemployment) & CC-BY-4.0 & 1990--2024; l0, l1, lp \\
metoffice\_hadcrut5 & Met Office Hadley Centre and University of East Anglia Climatic Research Unit / HadCRUT5 — Met Office Hadley Centre / CRU global surface temperature & OGL-UK-3.0 & 1850--2025; disputed, l0, l1, l2, lp \\
metoffice\_hadcrut5\_global & Met Office Hadley Centre and University of East Anglia Climatic Research Unit / HadCRUT5 5.2.0.0 — global annual analysis summary series & OGL-UK-3.0 & 1850--2025; l0 \\
nasa\_asdc\_glossac & NASA Langley ASDC / GloSSAC v2.22 Global Space-based Stratospheric Aerosol Climatology & CC-PDDC & 1979--2023; l0 \\
nasa\_gistemp & NASA Goddard Institute for Space Studies (GISS) / GISTEMP v4 — GISS Surface Temperature Analysis & CC-PDDC & 1880--2025; disputed, l0, l1, l2, lp \\
nasa\_gistemp\_global & NASA Goddard Institute for Space Studies (GISS) / GISTEMP v4 — global land+ocean annual anomaly series (GLB.Ts+dSST.csv) & CC-PDDC & 1880--2025; l0 \\
nasa\_podaac\_gmsl\_ascii & NASA GSFC / PO.DAAC / Global Mean Sea Level Trend from Integrated Multi-Mission Ocean Altimeters (TOPEX/Poseidon, Jason-1/2/3, Sentinel-6), v5.2 & CC0-1.0 & 1993--2024; l0 \\
noaa\_cpc\_nao & NOAA Climate Prediction Center / NOAA CPC North Atlantic Oscillation index (monthly) & CC-PDDC & 1950--2025; l0 \\
noaa\_cpc\_oni & NOAA Climate Prediction Center / NOAA CPC Oceanic Nino Index (ONI) & CC-PDDC & 1950--2025; l0 \\
noaa\_cpc\_roni & NOAA Climate Prediction Center / NOAA CPC Relative Oceanic Nino Index (RONI) & CC-PDDC & 1950--2025; l0 \\
noaa\_globaltemp & NOAA National Centers for Environmental Information (NCEI) / NOAA Global Surface Temperature Dataset (NOAAGlobalTemp) v6.1 & CC-PDDC & 1850--2025; disputed, l0, l1, l2, lp \\
noaa\_globaltemp\_global & NOAA National Centers for Environmental Information (NCEI) / NOAAGlobalTemp v6.1 — global land+ocean annual anomaly series & CC-PDDC & 1850--2025; l0 \\
noaa\_gml\_ghg\_trends & NOAA Global Monitoring Laboratory / NOAA GML Global Greenhouse Gas Reference Network (CO2/CH4/N2O/SF6 trends) & CC0-1.0 & 1979--2025; l0 \\
noaa\_gpcp & NOAA National Centers for Environmental Information (NCEI) / NASA GSFC / GPCP — Global Precipitation Climatology Project (monthly/daily) & CC-PDDC & 1979--2025; disputed, l0, l1, l2, lp \\
noaa\_ncei\_ohc & NOAA NCEI Ocean Climate Laboratory / NOAA NCEI Global Ocean Heat Content (Levitus et al., WOA-based; 0-700 m and 0-2000 m) & CC0-1.0 & 1955--2025; l0 \\
noaa\_ncei\_tsi\_cdr & NOAA NCEI / LASP University of Colorado / NOAA Climate Data Record: Total Solar Irradiance (NNL v1, LASP) & LicenseRef-NOAA-CDR-no-restrictions & 1610--2025; l0 \\
noaa\_psl\_amo & NOAA Physical Sciences Laboratory / NOAA PSL Atlantic Multidecadal Oscillation (Kaplan SST) & CC-PDDC & 1856--2022; l0 \\
oecd\_betterlifeindex & OECD / OECD Better Life Index & CC-BY-4.0 & 2004--2026; l1, lp \\
oecd\_capmf & OECD Environment Directorate (International Programme for Action on Climate) / Climate Actions and Policies Measurement Framework (CAPMF) & CC-BY-4.0 & 1990--2023; l1 \\
oecd\_eag & OECD / Education at a Glance (EAG) Indicators & CC-BY-4.0 & 1981--2025; l1, lp \\
oecd\_fdi & OECD / OECD International Direct Investment Statistics & CC-BY-4.0 & 2005--2025; l1, lp \\
oecd\_msti & OECD / OECD Main Science and Technology Indicators (MSTI) & CC-BY-4.0 & 1981--2025; l1, lp \\
oecd\_natacc & OECD / OECD National Accounts Statistics & CC-BY-4.0 & 1950--2025; l1, lp \\
oecd\_regional\_tl2 & OECD / OECD Regional Statistics — TL2 Large Regions & CC-BY-4.0 & 1980--2026; l1, l2, lp \\
oecd\_regpat & OECD / OECD REGPAT Database & CC-BY-4.0 & 1995--2024; l1, l2, lp \\
openalex & OurResearch / OpenAlex & CC0-1.0 & 1950--2025; l0, l1, lp \\
ophi\_mpi & Oxford Poverty and Human Development Initiative (OPHI), University of Oxford, and UNDP Human Development Report Office / Global Multidimensional Poverty Index (MPI) & CC-BY-4.0 & 2013--2024; l1, lp \\
ourairports & OurAirports (David Megginson) / OurAirports open data & CC-PDDC & n/a; l1, l2 \\
owid\_co2\_ghg\_emissions & Our World in Data (Global Change Data Lab / University of Oxford) / CO2 and Greenhouse Gas Emissions (Our World in Data) & CC-BY-4.0 & 1750--2024; l0, l1, lp \\
pbl\_grip & PBL Netherlands Environmental Assessment Agency / GRIP4 - Global Roads Inventory Project & CC0-1.0 & n/a; disputed, l0, l1, l2, lp \\
pwt11 & Groningen Growth and Development Centre, University of Groningen / Penn World Table (version 11.0) & CC-BY-4.0 & 1950--2023; l0, l1, lp \\
resolve\_ecoregions\_2017 & RESOLVE Biodiversity and Wildlife Solutions / RESOLVE Ecoregions 2017 & CC-BY-4.0 & n/a; disputed, l1, l2 \\
rice\_methane\_trade\_adjusted & Banja, Crippa \& Pagani (European Commission JRC), Zenodo / Global trade-adjusted methane emissions from rice cultivation (1990--2023) & CC-BY-4.0 & 1990--2023; l0, l1, lp \\
ucdp\_dyadic & Uppsala Conflict Data Program (Uppsala University), with PRIO / UCDP Dyadic Dataset v26.1 & CC-BY-4.0 & 1946--2025; l1 \\
ucdp\_nonstate\_conflict & Uppsala Conflict Data Program (Uppsala University), with PRIO / UCDP Non-State Conflict Dataset v26.1 & CC-BY-4.0 & 1989--2025; l1, lp \\
ucdp\_onesided\_violence & Uppsala Conflict Data Program (Uppsala University), with PRIO / UCDP One-sided Violence Dataset v26.1 & CC-BY-4.0 & 1989--2025; l1, lp \\
ucdp\_prio\_acd & Uppsala Conflict Data Program (Uppsala University) / PRIO / UCDP/PRIO Armed Conflict Dataset & CC-BY-4.0 & 1946--2025; l1 \\
undp\_gii & UNDP Human Development Report Office / Human Development Report data (incl. Gender Inequality Index) & CC-BY-3.0-IGO & 2020--2023; l0, l1, lp \\
undp\_hdr & UNDP Human Development Report Office / Human Development Report / Human Development Index (HDI) data & CC-BY-3.0-IGO & 1990--2023; l0, l1, lp \\
usda\_psd & US Department of Agriculture, Foreign Agricultural Service (USDA FAS) / Production, Supply and Distribution (PSD Online) & CC-BY-4.0 & 1960--2025; l0, l1, lp \\
usitc\_itpde & US International Trade Commission / International Trade and Production Database for Estimation (ITPD-E) & CC0-1.0 & 1986--2022; l0, l1, lp \\
worldbank\_edstats & World Bank / Education Statistics (EdStats) & CC-BY-4.0 & 1970--2016; l0, l1, lp \\
worldbank\_gem & World Bank / Global Economic Monitor & CC-BY-4.0 & 1996--2026; l1, lp \\
worldbank\_gender\_statistics & World Bank / Gender Statistics & CC-BY-4.0 & 1960--2025; l0, l1, lp \\
worldbank\_gfdd & World Bank / Global Financial Development Database & CC-BY-4.0 & 1960--2021; l0, l1, lp \\
worldbank\_hlo & World Bank / Harmonized Learning Outcomes (HLO) Database & CC-BY-4.0 & 2000--2017; l1 \\
worldbank\_hnp\_stats & World Bank / Health Nutrition and Population Statistics & CC-BY-4.0 & 1960--2025; l0, l1, lp \\
worldbank\_ids & World Bank / International Debt Statistics & CC-BY-4.0 & 1970--2024; l1, lp \\
worldbank\_pip & World Bank / Poverty and Inequality Platform (PIP) & CC-BY-4.0 & 1963--2025; l1, lp \\
worldbank\_wbl & World Bank / Women, Business and the Law (WBL) & CC-BY-4.0 & 1971--2026; l1 \\
worldbank\_wdi & World Bank / World Development Indicators (WDI) & CC-BY-4.0 & 1960--2025; l0, l1, lp \\
worldbank\_wgi & World Bank / Worldwide Governance Indicators (WGI) & CC-BY-4.0 & 1996--2025; l0, l1, lp \\
worldtensor & Rodriguez-Pardo, C. \& Tavoni, M. (Zenodo, 2026) / Data for WorldTensor: A Harmonized Dataset for Earth System Foundation Models & CC-BY-4.0 & 1900--2025; coastal\_12nm, coastal\_50km, disputed, l0, l1, l2, lp \\

\end{xltabular}
}

\FloatBarrier
\begin{table}[!htbp]
\centering
\caption{\textbf{Uncertainty census (R15).} Core variables carrying a publisher-reported uncertainty (standard error or interval bounds) by domain, level, kind, and nominal interval. Only 77 of 17,622 core variables (0.44\%, across 79 variable--level combinations) report uncertainty; zero independent source pairs are available for empirical calibration (census only).}\label{tab:si_r15}
\footnotesize
\begin{tabularx}{\linewidth}{>{\raggedright\arraybackslash}X l l l r}
\toprule
Domain & Level & Kind & Interval & Variables \\
\midrule
Agriculture and food & \texttt{l1} & \texttt{lower;upper} & Unspecified & 24 \\
Education and knowledge & \texttt{l1} & \texttt{se} & Unspecified & 38 \\
Education and knowledge & \texttt{l2} & \texttt{se} & Unspecified & 2 \\
Inequality and poverty & \texttt{l1} & \texttt{se;lower;upper} & 0.95 & 2 \\
Institutions, governance, and democracy & \texttt{l1} & \texttt{lower;upper} & 0.90 & 6 \\
Institutions, governance, and democracy & \texttt{l1} & \texttt{lower;upper} & Unspecified & 1 \\
Institutions, governance, and democracy & \texttt{l1} & \texttt{se} & Unspecified & 6 \\
\bottomrule
\end{tabularx}
\end{table}

\FloatBarrier
\begin{table}[!htbp]
\centering
\caption{\textbf{Years and paired sample sizes for Figure 8c.} Above the diagonal, entries count countries with both means. Below the diagonal, entries count regional units, including coastal remainders, with both deviations from their respective country means. For example, rows 1 and 6 pair 2020 temperature with 2010 HDI across 171 countries and 2,838 regions.}\label{tab:si_pairs}
\small
\setlength{\tabcolsep}{3.5pt}
\begin{tabular}{rlr*{11}{r}}
\toprule
 & Indicator & Year & 1 & 2 & 3 & 4 & 5 & 6 & 7 & 8 & 9 & 10 & 11 \\
\midrule
1 & Temperature & 2020 & --- & 206 & 177 & 206 & 142 & 171 & 193 & 206 & 206 & 206 & 179 \\
2 & Precipitation & 2020 & 3354 & --- & 177 & 206 & 142 & 171 & 193 & 206 & 206 & 206 & 179 \\
3 & NDVI & 2015 & 2983 & 2983 & --- & 177 & 138 & 167 & 177 & 177 & 177 & 177 & 171 \\
4 & PM$_{2.5}$ & 2020 & 3354 & 3354 & 2983 & --- & 142 & 171 & 193 & 206 & 206 & 206 & 179 \\
5 & GDP per capita & 2010 & 2354 & 2354 & 2304 & 2354 & --- & 134 & 142 & 142 & 142 & 142 & 136 \\
6 & HDI & 2010 & 2838 & 2838 & 2816 & 2838 & 2230 & --- & 171 & 171 & 171 & 171 & 171 \\
7 & Night lights & 2018 & 3197 & 3197 & 2982 & 3197 & 2354 & 2838 & --- & 193 & 193 & 193 & 179 \\
8 & NO$_2$ & 2020 & 3354 & 3354 & 2983 & 3354 & 2354 & 2838 & 3197 & --- & 206 & 206 & 179 \\
9 & N fertiliser & 2019 & 3354 & 3354 & 2983 & 3354 & 2354 & 2838 & 3197 & 3354 & --- & 206 & 179 \\
10 & Fossil CO$_2$ & 2020 & 3354 & 3354 & 2983 & 3354 & 2354 & 2838 & 3197 & 3354 & 3354 & --- & 179 \\
11 & Population density & 2014 & 2875 & 2875 & 2836 & 2875 & 2239 & 2814 & 2875 & 2875 & 2875 & 2875 & --- \\
\bottomrule
\end{tabular}
\par\medskip
\begin{minipage}{0.96\linewidth}
For each indicator we chose the year in 2010--2020 with the greatest coverage of regional weight (minimum 80\%), breaking ties in favour of the later year. We weighted regional values by population for GDP per capita, HDI, night lights and population density, and by area for the other indicators. A country mean required at least 90\% of its regional weight.

\smallskip
We calculated Spearman correlations separately for each pair. The upper triangle requires at least five countries. For the lower triangle we subtracted each indicator's country mean before pairing regional values, retained countries with at least five paired regions and pooled the deviations. Each region contributes one observation. The pooled sample must contain at least 30 regions from at least five countries.
\end{minipage}
\end{table}

\begin{table}[!htbp]
\centering
\caption{\textbf{Research applications and software entry points.} The PyTorch~\cite{paszke2019} and JAX loaders align observations across levels. The observation mask treats \texttt{no\_observed\_members} as unobserved.}\label{tab:applications}
\fontsize{8.5}{10}\selectfont
\setlength{\tabcolsep}{3.5pt}
\begin{tabularx}{\linewidth}{@{}>{\raggedright\arraybackslash}p{79pt}>{\raggedright\arraybackslash}p{188pt}>{\raggedright\arraybackslash}X@{}}
\toprule
Application & Panel features used & Schema / API entry point \\
\midrule
Geospatial machine learning & \texttt{L2}--\texttt{L1}--\texttt{LP}--\texttt{L0} tree with parent--child adjacency; shared $0.25^\circ$ lineage with WorldTensor; observed/imputed masks & \texttt{matrioskale.torch.NestedDataset}, \texttt{matrioskale.jax.load\_hierarchy}, \texttt{membership}, \texttt{transforms.parquet}; pair with WorldTensor rasters \\
Automated data queries & Deterministic \texttt{pint} unit expressions; non-convertible monetary price bases; closed \texttt{flag} grammar; explicit imputation flags; verbatim provenance & \texttt{matrioskale.agent} (\texttt{tool\_schemas}, \texttt{check\_unit\_compatibility}, \texttt{query\_panel}), \texttt{variables.parquet}, \texttt{croissant.json} \\
Sensitivity to scale and boundaries & Identical indicators across scales, weights, border modes, and competing sources mapped to shared \texttt{concept\_id} & Sweep \texttt{level} (\texttt{l2}/\texttt{l1}/\texttt{lp}), \texttt{stat} (\texttt{mean\_aw}/\texttt{mean\_pw}), and sources per concept \\
Coherent hierarchical forecasting \& IAM hindcasting & Parent--child closure; native regions of seven IAMs (WITCH, REMIND, MESSAGE, IMAGE, GCAM, AIM, COFFEE) aligned to \texttt{L1}/\texttt{L2} & Reconcile subnational forecasts to \texttt{LP}/\texttt{L0} totals; filter \texttt{level=lp} for IAM calibration \\
Historical political economy \& institutional shocks & Contiguous border versioning (1 July rule, 39 transitions); dated EU (1958--2025) and World Bank income (1987--2025) memberships & Join \texttt{units.parquet} (\texttt{unit\_version}) and dated \texttt{LP} rows for DiD or synthetic control on accessions, exits, and splits \\
Coastal risk \& adaptation finance & Geodesic \texttt{coastal\_50km}/\texttt{coastal\_12nm} bands paired with \texttt{L1}/\texttt{L2} macro, demographic, and governance series; CC BY 4.0 & Combine \texttt{level=coastal\_50km} hazards with \texttt{l1}/\texttt{l2} macro and \texttt{mean\_pw} exposure; screen \texttt{allocation\_exceeds\_area} \\
\bottomrule
\end{tabularx}
\end{table}

\FloatBarrier

\clearpage

\section*{Supplementary Figures}
\markboth{Supplementary Figures}{}

\begin{figure}[!htbp]
\centering
\includegraphics[width=\linewidth,height=0.76\textheight,keepaspectratio]{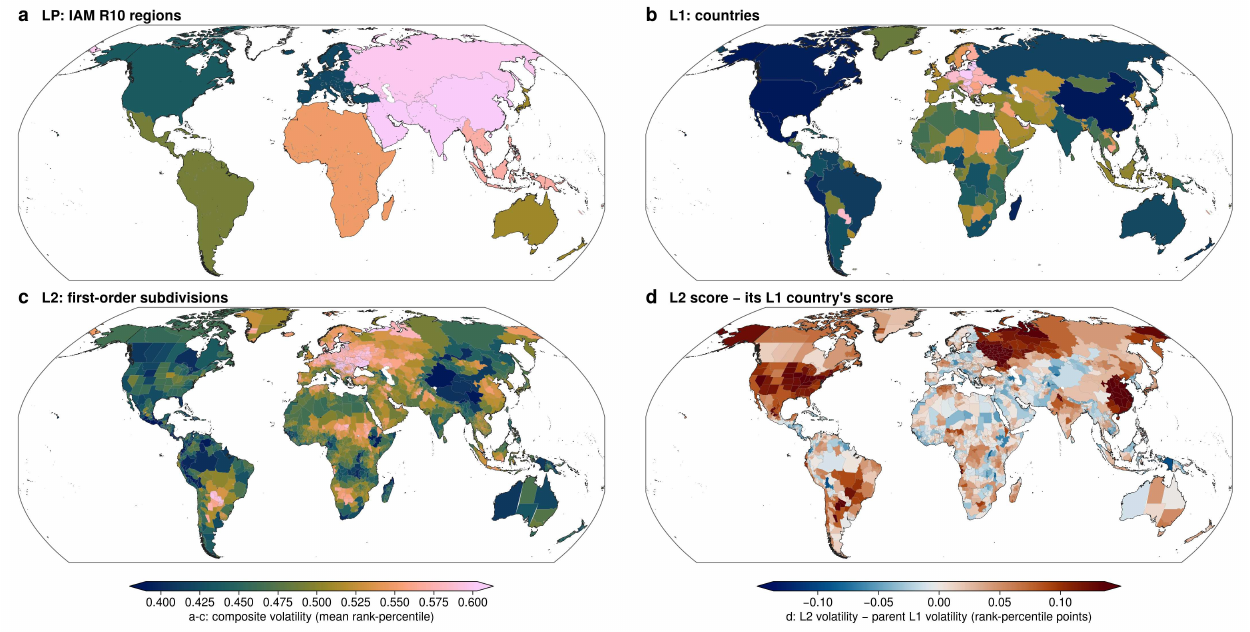}
\caption{\textbf{Temporal volatility.} \textbf{a--c}, We ranked IAM R10 groups, countries and regions separately. Each score averages the percentile ranks of normalised standard deviation, mean absolute annual change and the absolute difference between the first and last ten-value means. A series needs 20 observations to be scored, an indicator needs 90\% polygon coverage and a unit needs 80\% indicator coverage. \textbf{d}, Regional minus national percentile rank, clipped at $\pm0.136$, and blank areas lack scores.}\label{fig:si_volatility}
\end{figure}

\begin{figure}[!htbp]
\centering
\includegraphics[width=\linewidth,height=0.76\textheight,keepaspectratio]{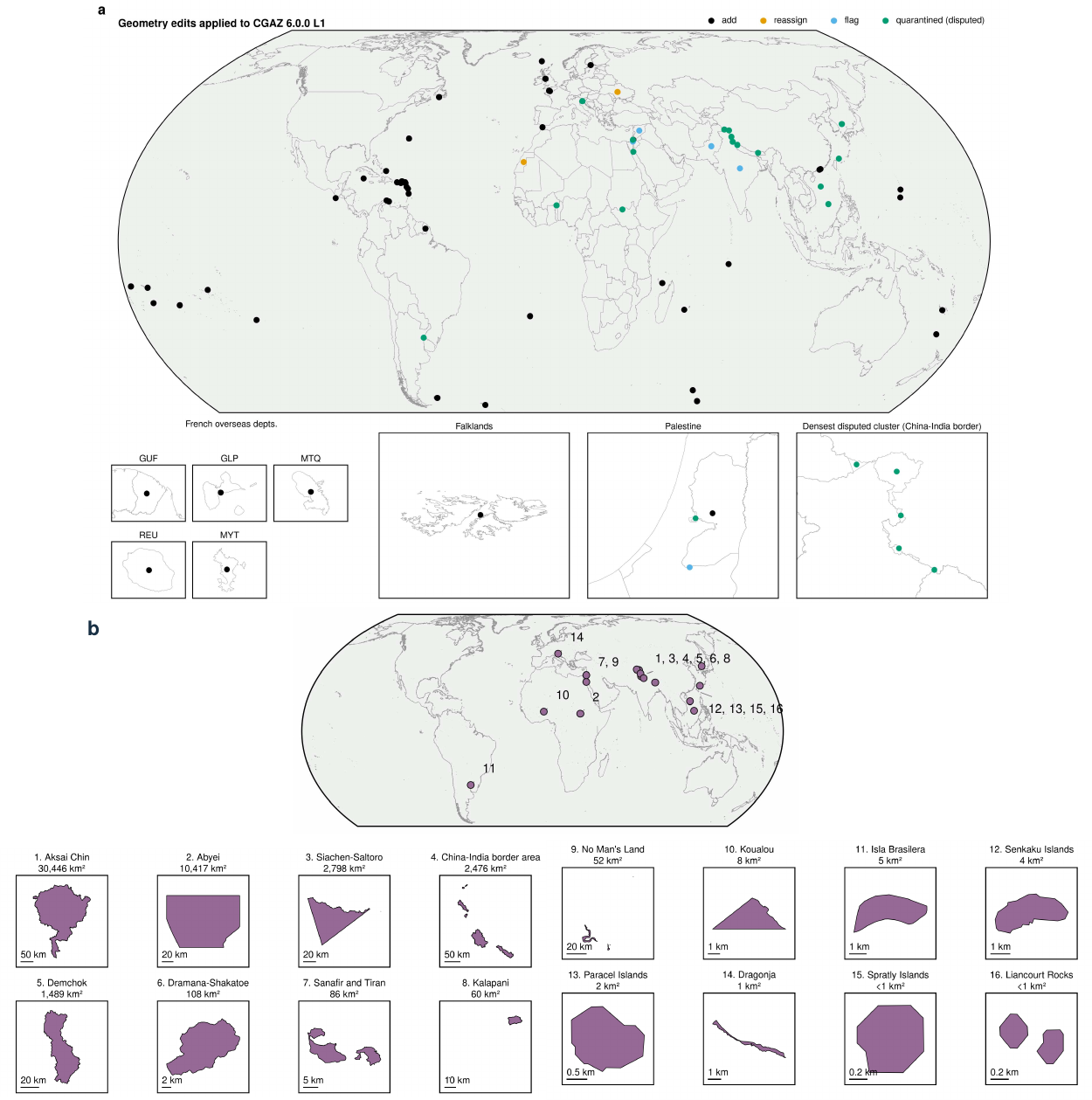}
\caption{\textbf{Boundary edits and disputed territories.} \textbf{a}, The 73 audited changes to geoBoundaries CGAZ v6.0.0. \textbf{b}, Equal-area insets, each with its own scale, locate the 16 territories without a UN statistical assignment.}\label{fig:si_geometry_crosswalk}
\end{figure}

\begin{figure}[!htbp]
\centering
\includegraphics[width=\linewidth,height=0.76\textheight,keepaspectratio]{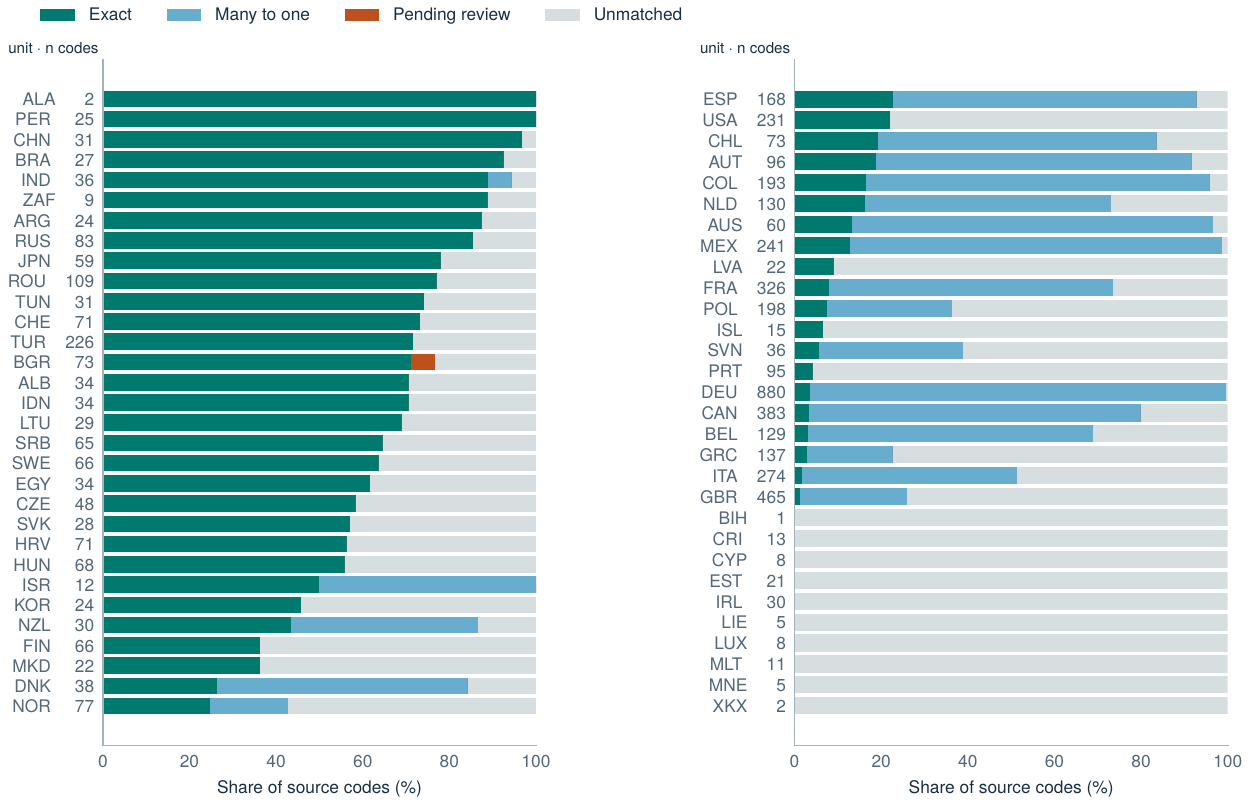}
\caption{\textbf{Regional code matches.} Of 5,808 Eurostat and OECD codes, 1,346 match 933 subdivisions exactly, because multiple vintages can identify the same subdivision. Ten of 61 jurisdictions have no exact matches.}\label{fig:si_regional_crosswalk}
\end{figure}

\begin{figure}[!htbp]
\centering
\includegraphics[width=\linewidth,height=0.76\textheight,keepaspectratio]{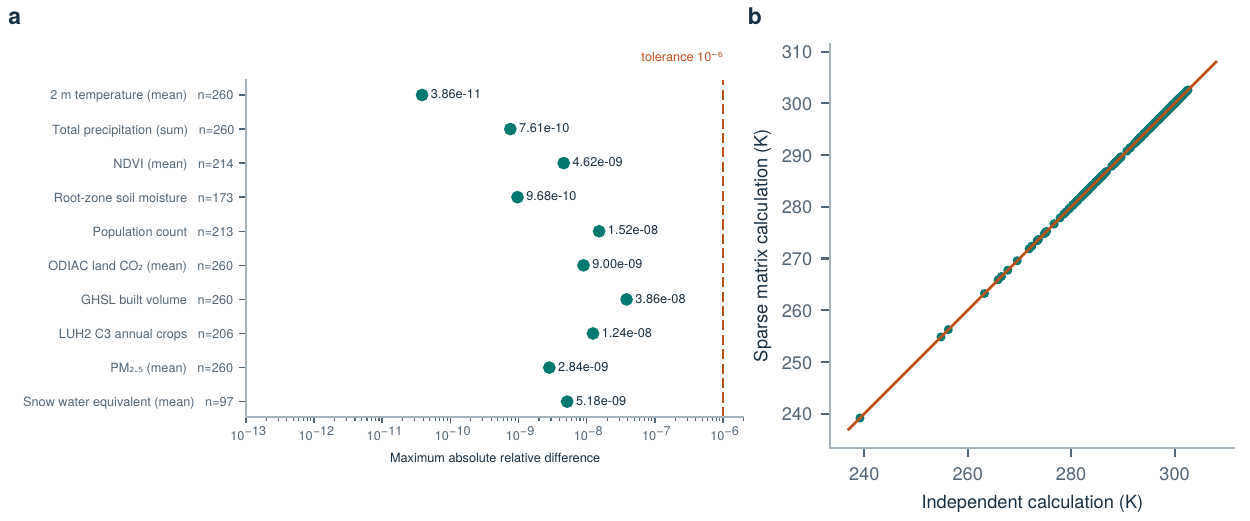}
\caption{\textbf{Numerical agreement on identical inputs (R9).} \textbf{a}, Maximum absolute relative differences across 2,203 rows between sparse aggregation and independent \texttt{EPSG:6933} calculations. We compared totals for population and built volume, and area means for the other variables. The dashed line marks $10^{-6}$. \textbf{b}, Paired temperatures for 260 units are plotted against the equality line.}\label{fig:si_method_sensitivity}
\end{figure}

\begin{figure}[!htbp]
\centering
\includegraphics[width=\linewidth,height=0.76\textheight,keepaspectratio]{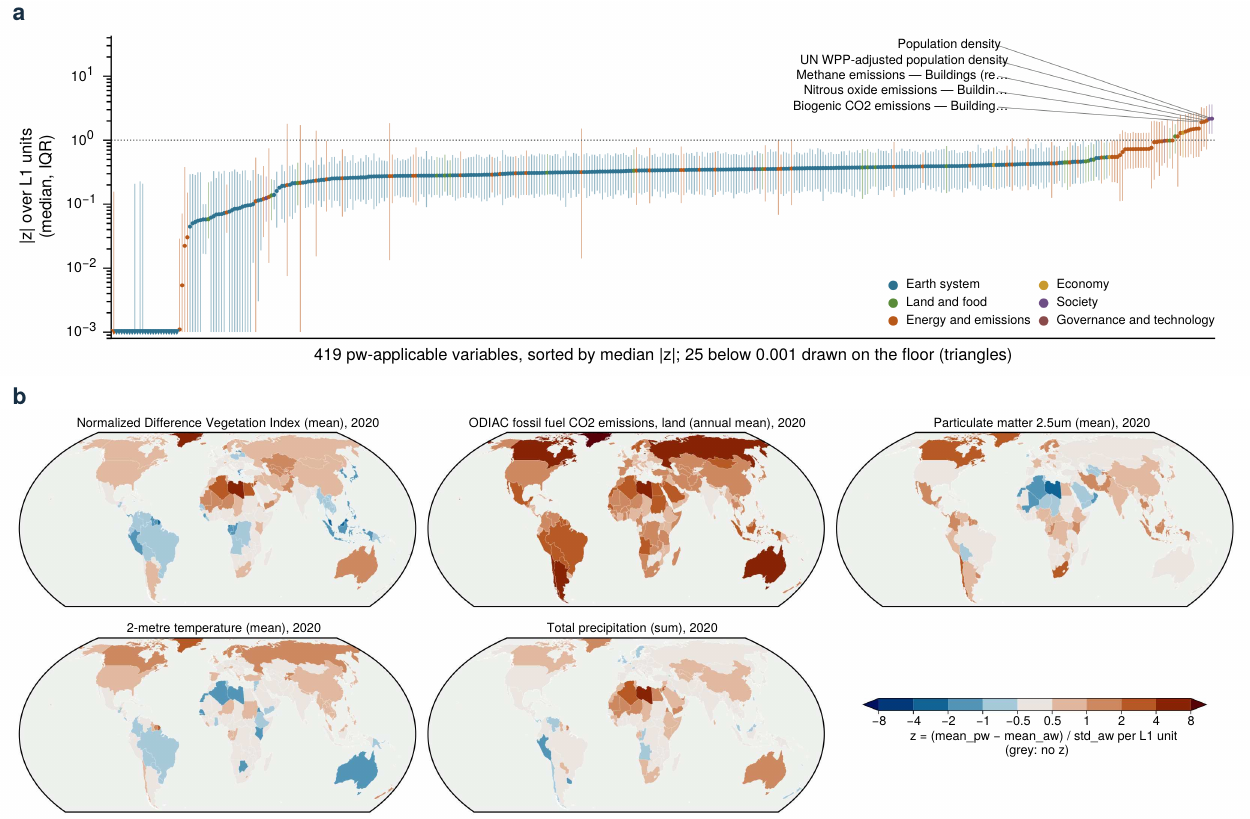}
\caption{\textbf{Population weighting (R1).} \textbf{a}, Medians and interquartile ranges of $|z|$ across countries for 419 fields, where $z=(\texttt{mean\_pw}-\texttt{mean\_aw})/\texttt{std\_aw}$. The plotting floor is $10^{-3}$. Sampling follows Fig.~2c of the main text. \textbf{b}, Signed gaps for five fields on a common scale.}\label{fig:si_pw_divergence}
\end{figure}

\begin{figure}[!htbp]
\centering
\includegraphics[width=\linewidth,height=0.76\textheight,keepaspectratio]{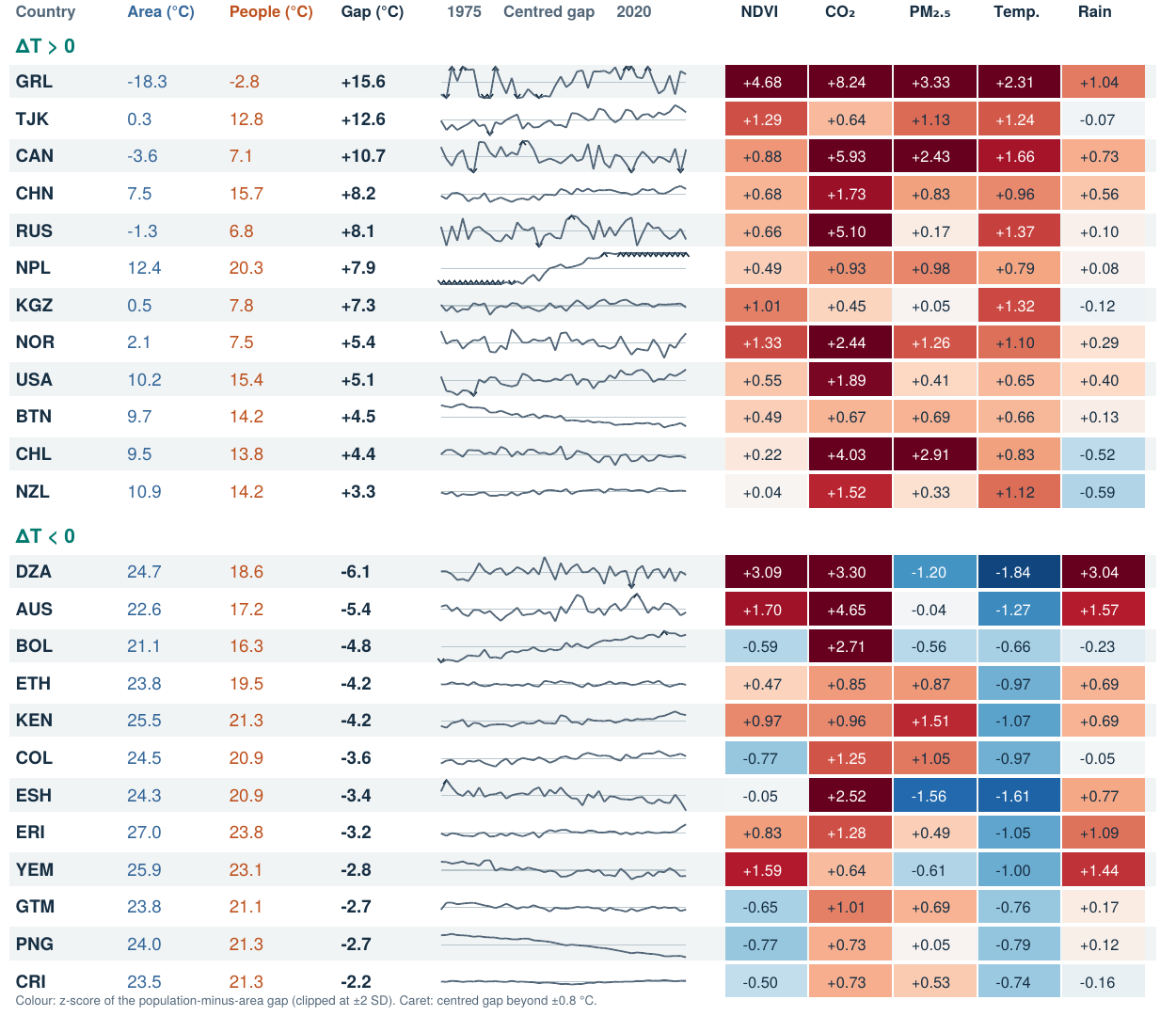}
\caption{\textbf{Country weighting gaps.} The 12 most positive and 12 most negative national temperature gaps in 2020 (population minus area means). Trajectories subtract each country's 1975--2020 mean gap, and carets mark values beyond $\pm0.8\,^\circ$C. Heatmap colours saturate at $z=\pm2$.}\label{fig:si_country_exposure}
\end{figure}

\begin{figure}[!htbp]
\centering
\includegraphics[width=\linewidth,height=0.86\textheight,keepaspectratio]{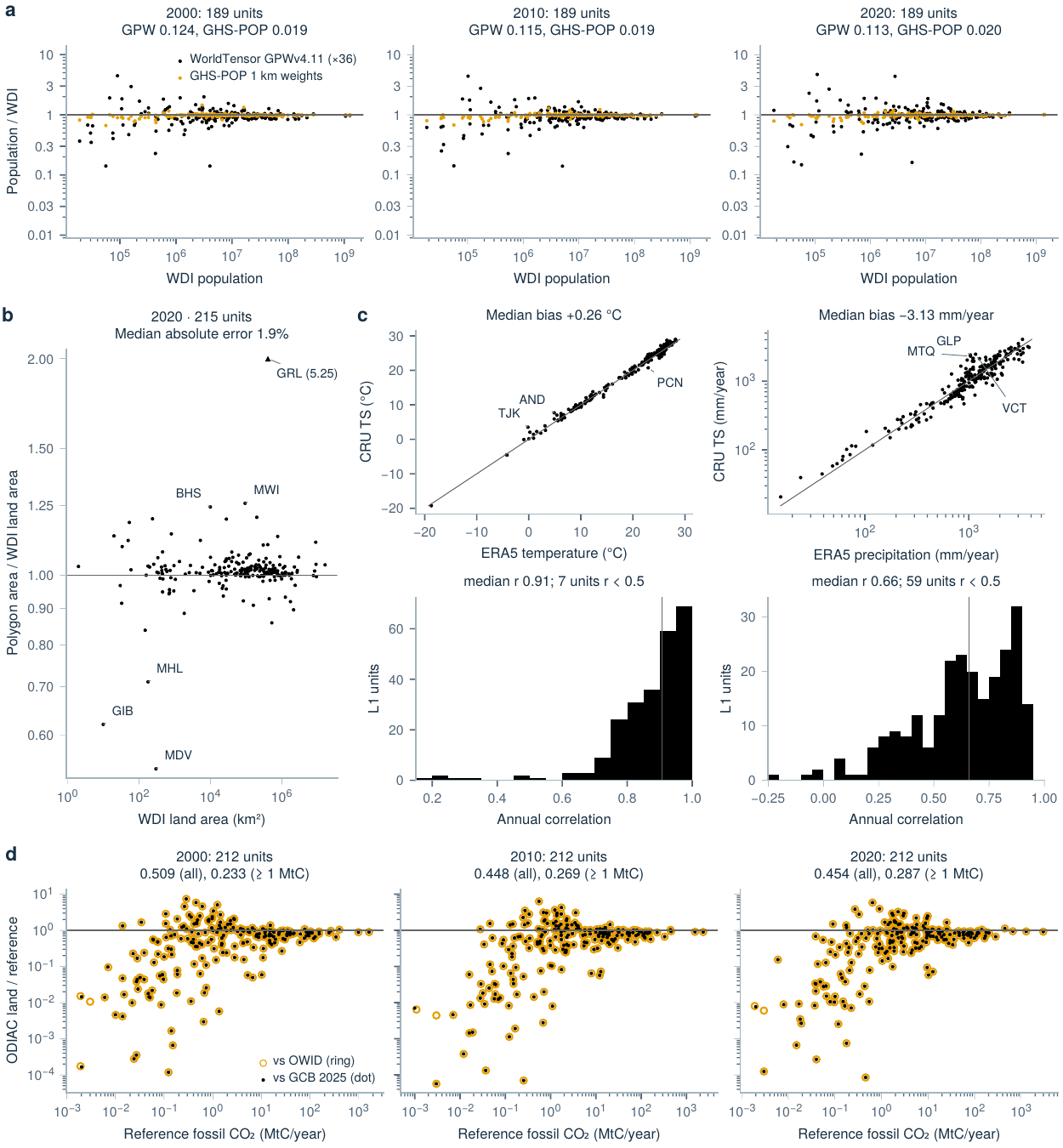}
\caption{\textbf{External comparisons (R2--R5).} \textbf{a}, Population ratios to WDI for 189 matched units. Labels give median absolute relative errors for GPW then GHS-POP. \textbf{b}, Land-area ratios for 215 units. Greenland exceeds the axis limit. \textbf{c}, CRU TS minus WorldTensor ERA5 biases and annual correlations (242 units, 1950--2024). \textbf{d}, ODIAC emission ratios. Errors against GCB cover all units then emitters of at least 1 MtC per year.}\label{fig:si_external_detail}
\end{figure}

\begin{figure}[!htbp]
\centering
\includegraphics[width=\linewidth,height=0.76\textheight,keepaspectratio]{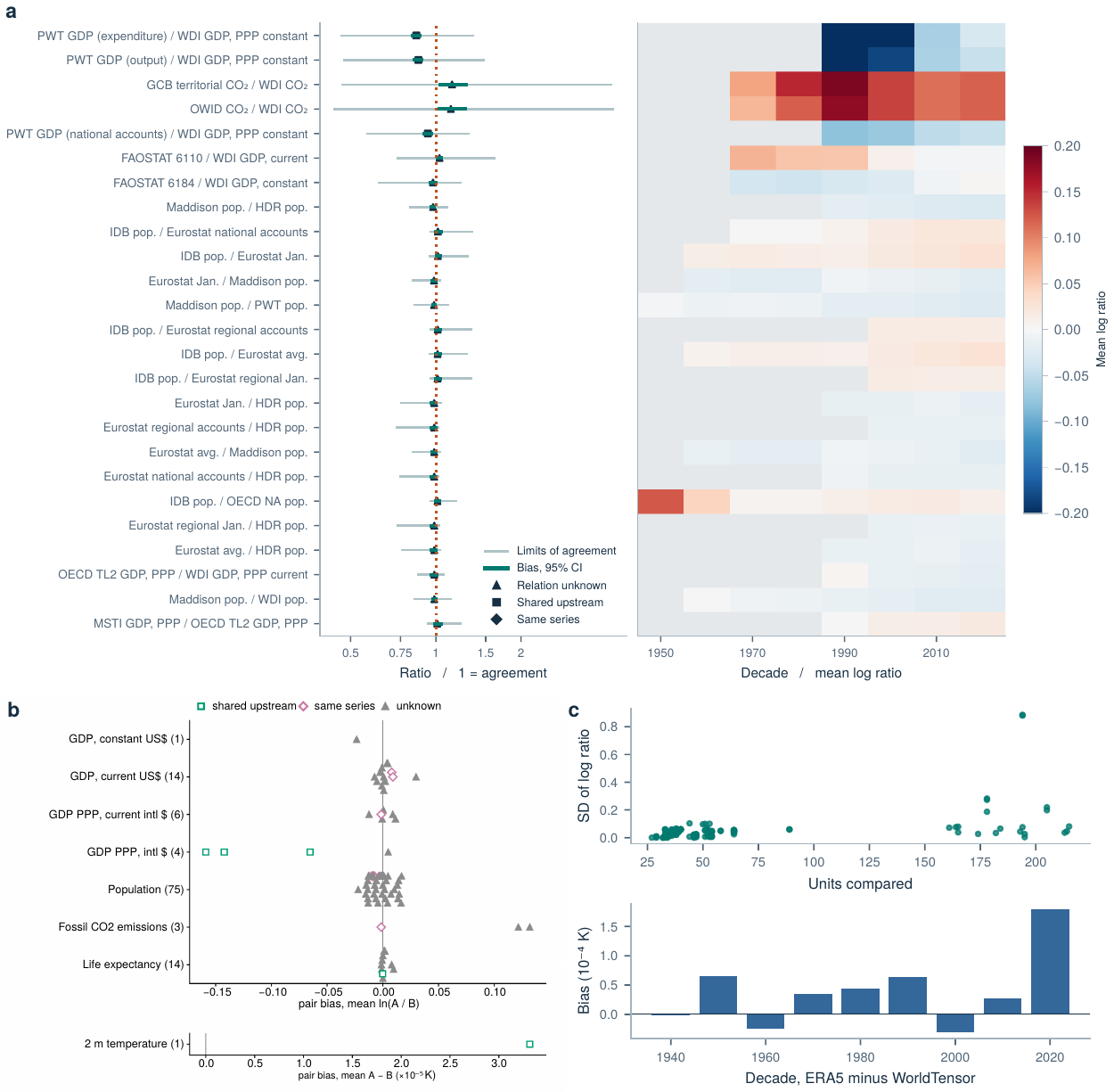}
\caption{\textbf{Cross-source agreement (R10).} \textbf{a}, Geometric mean ratios for the 25 pairs with the largest absolute mean log ratios. Dark bars show unit-clustered 95\% bootstrap intervals and pale bars the central 95\% of observations. Decadal mean log ratios saturate at $\pm0.2$. Grey marks missing decades. \textbf{b}, All 118 pairs by concept and source dependence. \textbf{c}, Log-ratio SD by sample size and decadal ERA5 minus WorldTensor temperature bias (K).}\label{fig:si_r10}
\end{figure}

\begin{figure}[!htbp]
\centering
\includegraphics[width=\linewidth,height=0.76\textheight,keepaspectratio]{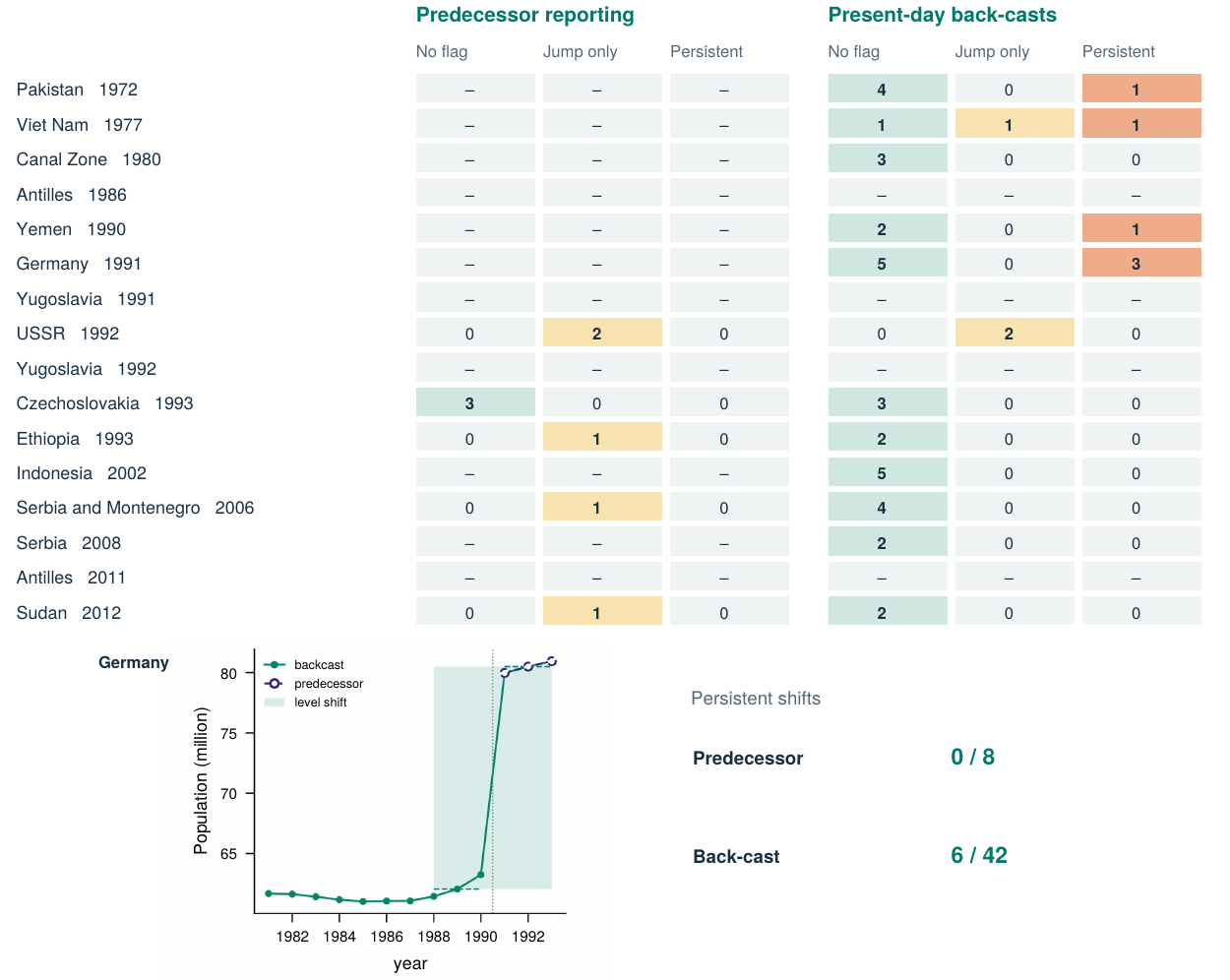}
\caption{\textbf{Continuity at 16 territorial transitions (R11).} Counts distinguish jumps from persistent shifts of at least 2\%. Dashes indicate that no eligible test exists, whereas zeros indicate no occurrences among the tested series. German reunification enters the annual record in 1991, with eight back-cast tests and no predecessor test.}\label{fig:si_r11_r13}
\end{figure}

\begin{figure}[!htbp]
\centering
\includegraphics[width=\linewidth,height=0.86\textheight,keepaspectratio]{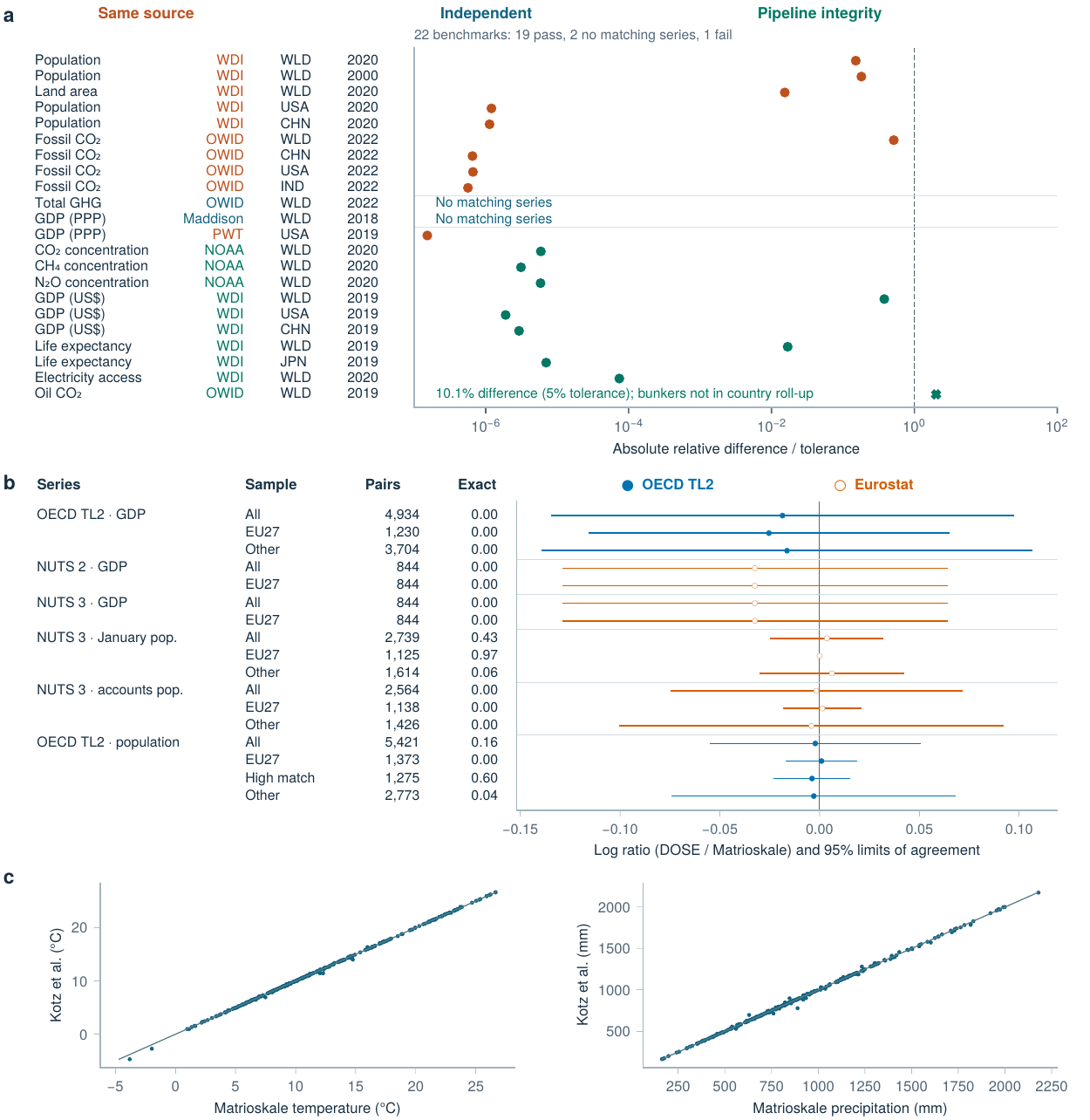}
\caption{\textbf{Benchmark audit (R14 and R16).} \textbf{a}, The dashed line marks tolerance. The cross marks the sole failure among 20 evaluated checks. Neither independent benchmark matched a series. \textbf{b}, DOSE log ratios and 95\% limits of agreement for 341 of 1,660 candidate regions. Pairs count region-years. Exact matches satisfy $|\ln(\mathrm{DOSE}/\mathrm{Matrioskale})|<10^{-6}$. High match denotes non-EU countries exceeding 50\% exact agreement. Orange marks shared Eurostat inputs. \textbf{c}, Both datasets use ERA5 for the 291 regions matched to Kotz et al.~\cite{kotz2022}.}\label{fig:si_r14_r16}
\end{figure}

\begin{figure}[!htbp]
\centering
\includegraphics[width=\linewidth,height=0.76\textheight,keepaspectratio]{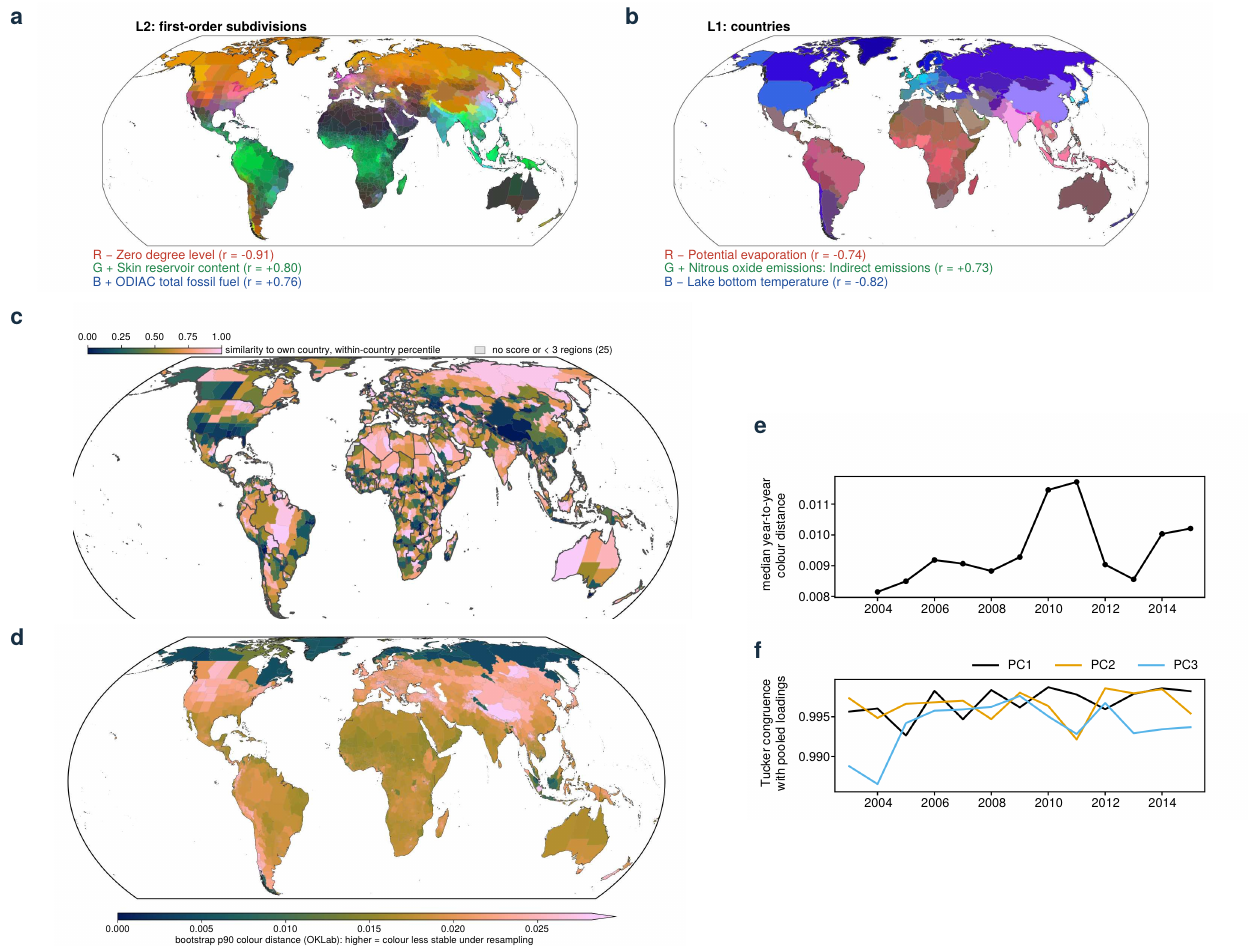}
\caption{\textbf{Regional and national profiles.} \textbf{a,b}, Regional and national colours come from separate 2015 independent component fits. \textbf{c}, Within-country percentile of cosine similarity to the national profile in shared PCA space (minimum three regions). \textbf{d}, Bootstrap 90th-percentile OKLab distance. Smaller values indicate greater stability. \textbf{e,f}, Annual colour changes and PC1--PC3 congruence with pooled loadings, 2004--2015.}\label{fig:si_embedding_stability}
\end{figure}

\begin{figure}[!htbp]
\centering
\includegraphics[width=\linewidth,height=0.76\textheight,keepaspectratio]{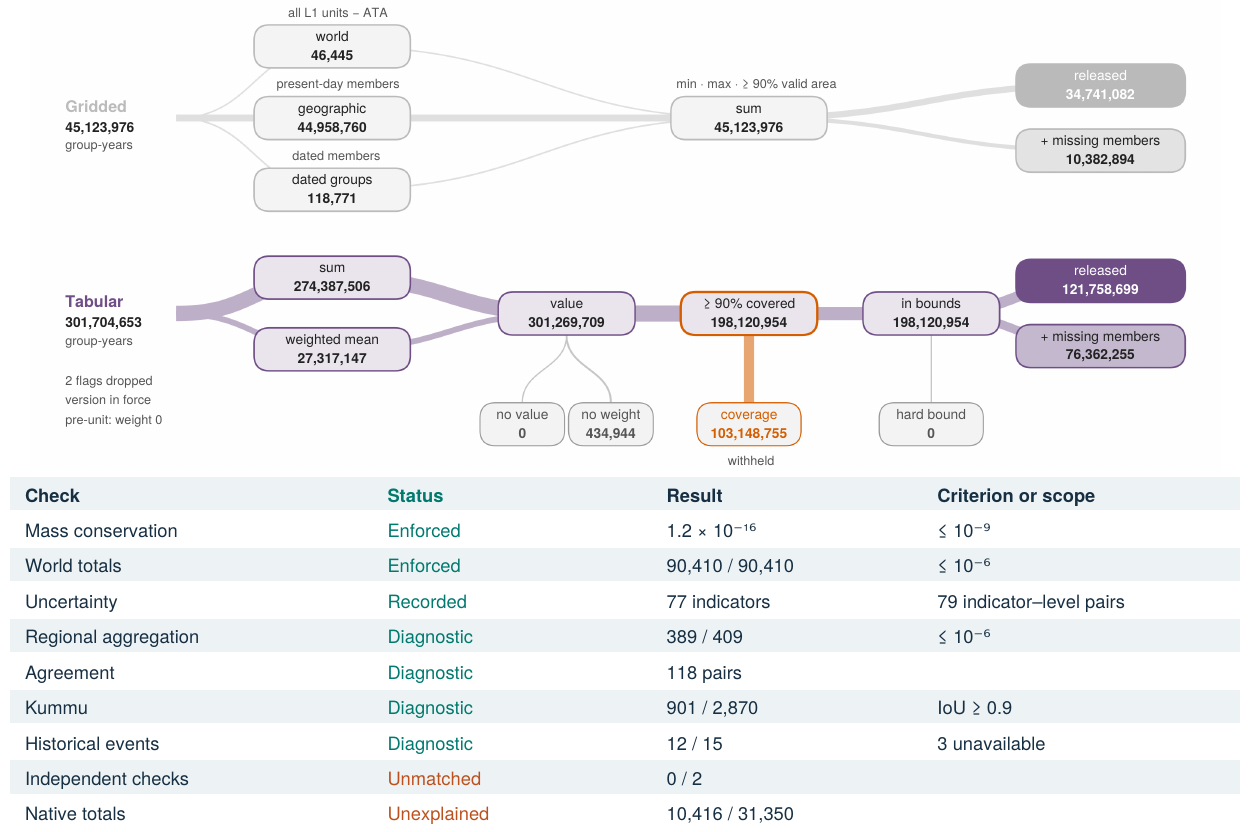}
\caption{\textbf{Aggregation and quality checks.} Country, regional and coastal gridded estimates require 50\% valid area, and population-weighted means also require 50\% valid population. Group and world roll-ups require 90\% coverage by reference weight. The matrix distinguishes release requirements from diagnostics. The Kummu count records geographical matches to the v4 administrative table (doi:10.5281/zenodo.18429133). WorldTensor uses the v3 grid.}\label{fig:si_pipeline_governance}
\end{figure}

\begin{figure}[!htbp]
\centering
\includegraphics[width=\linewidth,height=0.76\textheight,keepaspectratio]{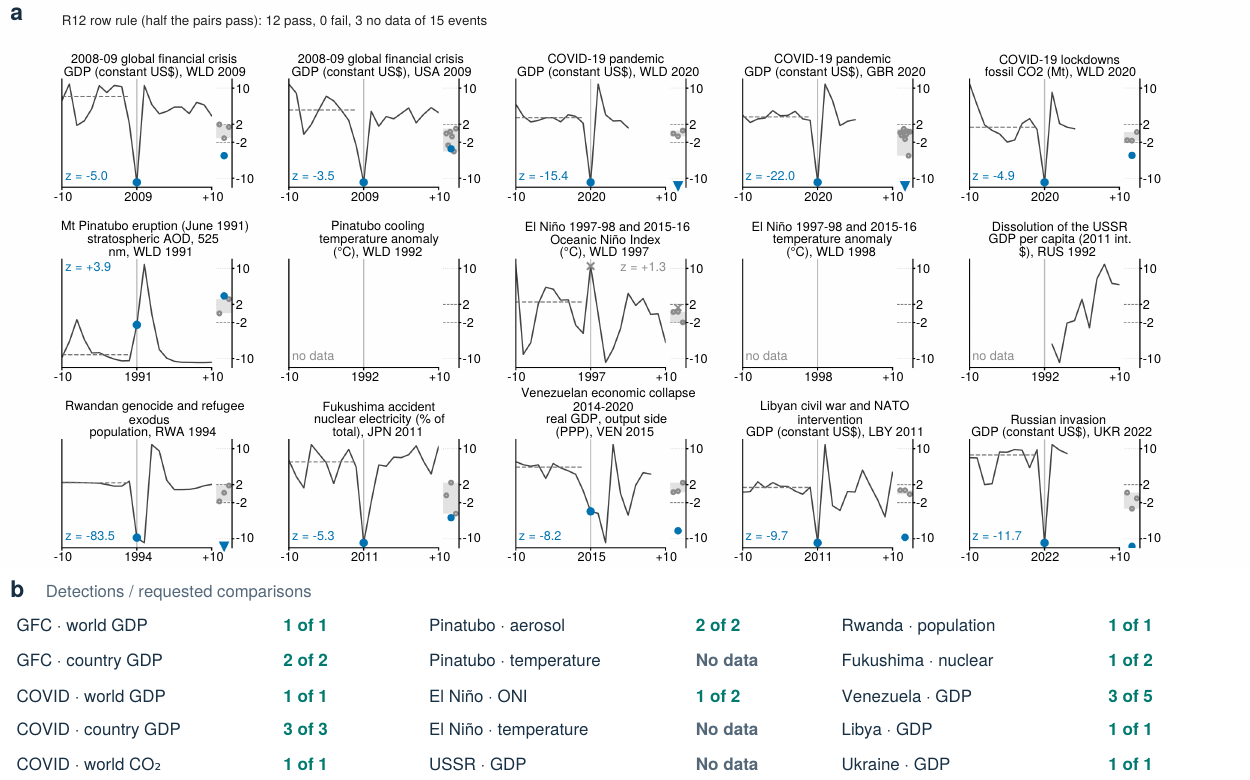}
\caption{\textbf{Historical shocks (R12).} \textbf{a}, The displayed series detect 11 events. \textbf{b}, Across all requested comparisons, 12 of 15 events pass and three lack data, while six of 44 evaluable controls trigger false positives.}\label{fig:si_shocks}
\end{figure}

\begin{figure}[!htbp]
\centering
\includegraphics[width=\linewidth,height=0.76\textheight,keepaspectratio]{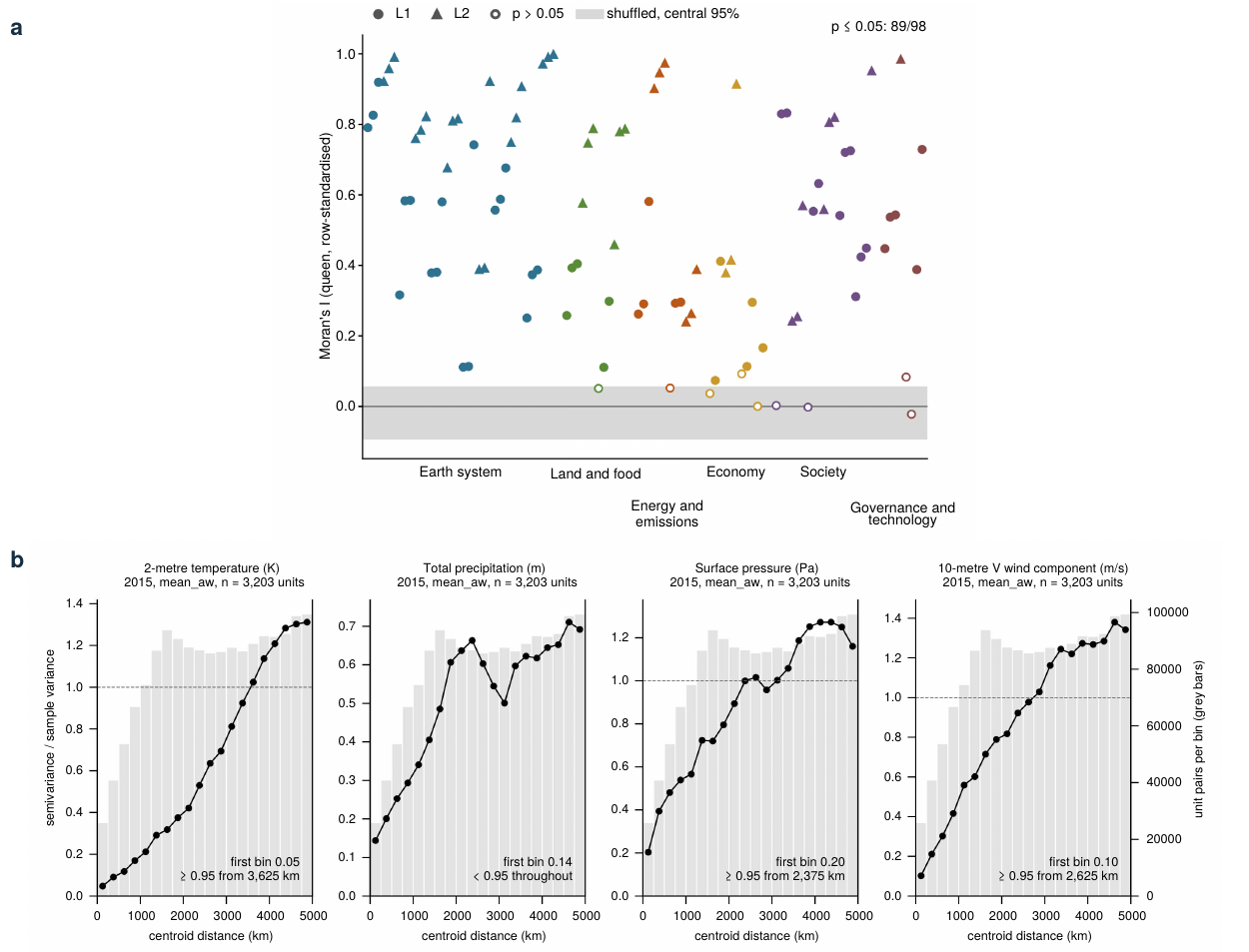}
\caption{\textbf{Spatial structure (R13).} \textbf{a}, Moran's $I$ for 79 indicators in 2015 (57 country and 41 regional tests). We excluded missing observations and units without an observed neighbour sharing an edge or vertex. We normalised neighbour weights by row and used 999 permutations per two-sided test. At nominal $p\le0.05$, 89 tests met the threshold versus five after one additional shuffle. \textbf{b}, Normalised semivariograms for 3,203 subdivisions extend to half the maximum centroid distance. Ranges mark 95\% of the sill.}\label{fig:signal_spatial}
\end{figure}

\clearpage
\begin{figure}[!ht]
\centering
\includegraphics[width=\linewidth,height=0.76\textheight,keepaspectratio]{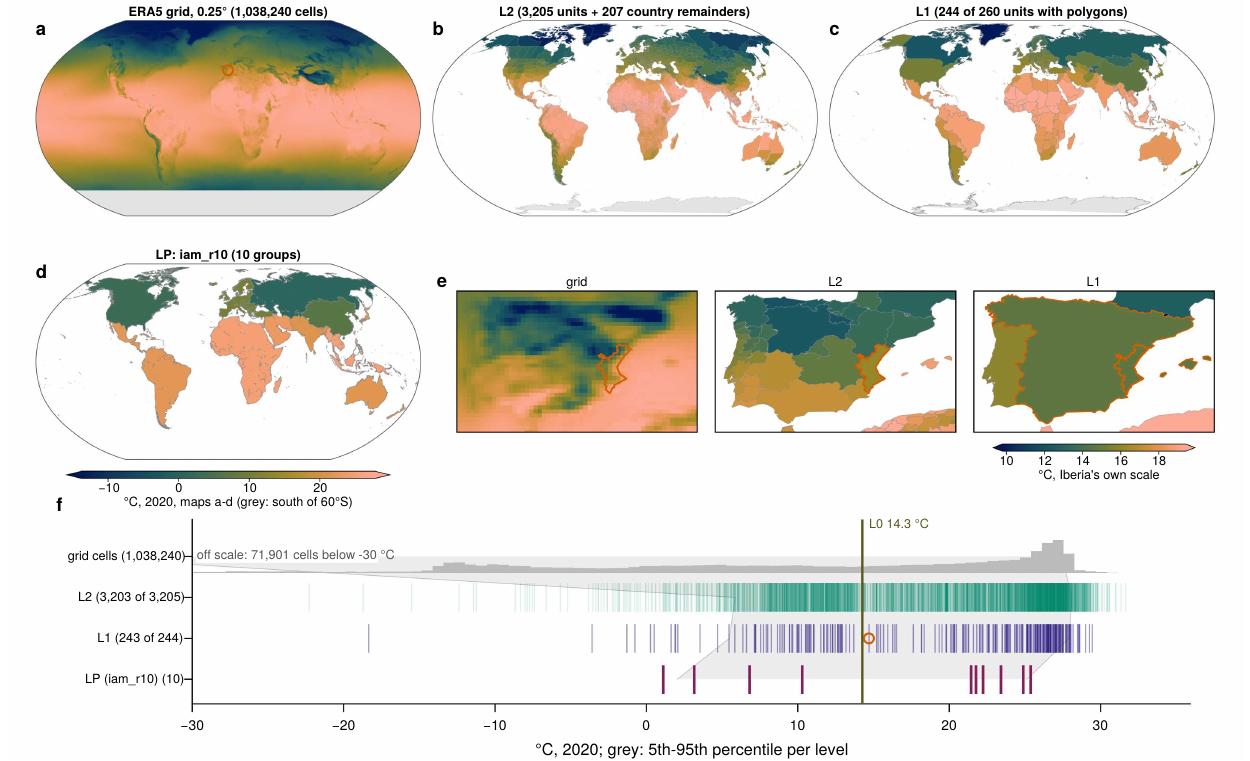}
\caption{\textbf{ERA5 temperature in 2020.} \textbf{a--d}, Annual mean 2 m temperature on the $0.25^\circ$ grid, followed by area-weighted means for regions (including remainders), countries, and IAM R10 groups. \textbf{e}, Iberian Peninsula on a local scale. \textbf{f}, Distributions across levels around the global mean of $14.3\,^\circ$C.}\label{fig:si_temperature_scales}
\end{figure}

\FloatBarrier
\phantomsection\label{sec:si_refs}
\renewcommand{\refname}{Supplementary References}
\markboth{Supplementary Figures and References}{}
\bibliographystyle{naturemag-doi}
\bibliography{bibliography}